\documentclass{article} % For LaTeX2e
\usepackage{iclr2027_conference,times}
\usepackage{graphicx}

\usepackage{amsmath,amsfonts,bm}

\def\eqref#1{equation~\ref{#1}}
\def\Eqref#1{Equation~\ref{#1}}
\def\1{\bm{1}}

\DeclareMathAlphabet{\mathsfit}{\encodingdefault}{\sfdefault}{m}{sl}
\SetMathAlphabet{\mathsfit}{bold}{\encodingdefault}{\sfdefault}{bx}{n}

\usepackage{hyperref}
\usepackage{url}

\usepackage{booktabs}
\usepackage{tabularx}

\title{Cross-modal drifting}

\author{Felipe Colombelli, Jen-Hung Wang, Kevin Smith \& Gisele Miranda \\[4pt]
Department of Computational Science and Technology, \\
KTH Royal Institute of Technology, Stockholm, Sweden \\[4pt]
Science for Life Laboratory (SciLifeLab), \\
KTH Royal Institute of Technology, Stockholm, Sweden \\[4pt]
{\small\texttt{\{felco,jen-hung.wang,kevin.smith,gisele.miranda\}@scilifelab.se}} \\
\url{https://github.com/mirandaresearchlab/cmdrift}
}
\iclrfinalcopy % Uncomment for camera-ready version, but NOT for submission.
\begin{document}

\maketitle
\lhead{Preprint}

% \begin{figure}[tbh]
%   \centering
%   \includegraphics[width=\textwidth]{figures/evolution_sketch-v2_rep42_kgd_proxy_cdc_train.pdf}
%   \caption{CMD samples across training on the 2-dimensional cat$\to$dog task (Appendix~\ref{app:sketch}). Each panel shows
%   the generated points for the 256 test sources (5 draws each) at one checkpoint, coloured
%   by source stroke (Figure~\ref{fig:sketch_strokes}), over the target drawing (grey).
%   Checkpoints are log-spaced; the red panel is the one selected by early stopping on the
%   validation energy score.}
%   \label{fig:sketch_evolution}
% \end{figure}

\begin{abstract}
Learning a conditional distribution from paired modalities can be challenging when each source observation has only one observed target. 
For conditional drifting, using that single paired target as the empirical target specifies a point mass rather than the population-conditional.
We introduce cross-modal drifting (CMD), a framework that constructs a conditional target proxy from the paired targets of nearby source observations, weighted by their source-space proximity. 
A drifting field trains the generator to match this proxy.
We evaluate both the original and kernel-gradient drifting fields, with optional smoothing of the proxy using local target-space covariance.
The resulting generator produces each sample in a single network evaluation, with no neighborhood retrieval required at inference.
On the biological benchmarks, CMD variants achieve the lowest mean Energy Score among the evaluated methods, with the best field depending on the dataset.
A component ablation supports the benefits of the proposed conditional proxy and, in most settings, of local covariance smoothing.

\end{abstract}

\begin{figure}[tbh]
  \centering
  \includegraphics[width=\textwidth]{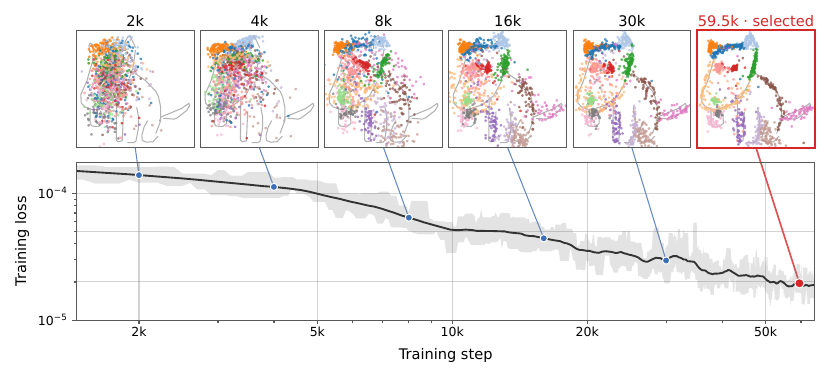}
\caption{CMD samples across training on the 2-dimensional cat$\to$dog task. A point on cat stroke $k$ is paired with a uniformly drawn point on dog stroke $k$; the construction is given in Appendix~\ref{app:sketch} and Figure~\ref{fig:sketch_strokes}. Each panel shows the generated points for the 256 test sources (5 draws each) at one checkpoint, coloured by source stroke, over the target drawing in grey. Checkpoints are log-spaced, and the red panel marks the checkpoint selected by early stopping.}

  \label{fig:sketch_evolution}
\end{figure}

\section{Introduction}
\label{sec:intro}

Many modern generative models learn a transport from a simple reference distribution to a complex data distribution, with optimal transport providing a principled geometry for constructing couplings and probability paths \citep{gabriel2019computational,lipman2022flow,tong2023improving}.
Diffusion models, score-based models, and continuous normalizing flows implement this transport through time-indexed dynamics, typically requiring repeated neural function evaluations at inference \citep{ho2020denoising,song2020score,lipman2022flow}.
This sampling cost has motivated methods that learn to traverse the generative trajectory in a single evaluation.
Improved consistency training (iCT) maps points along a probability-flow trajectory to a common endpoint \citep{song2024improved}, while Shortcut Models bootstrap longer transitions from shorter ones \citep{frans2025one}.
MeanFlow and improved MeanFlow (iMeanFlow) instead learn average velocities over time intervals \citep{geng2026mean,geng2026improved}.
These approaches retain time- or noise-indexed trajectories while reducing the number of evaluations needed to traverse them.

Drifting Models instead evolve the generator's pushforward distribution during training through an attractive-repulsive field, leaving a single noise-to-sample evaluation at inference \citep{deng2026generative}.
Kernel-Gradient Drifting (KGD) generalizes this construction by replacing displacement-based directions with kernel gradients \citep{esteban2026kernel}.
Its field equals the difference between the scores of the kernel-smoothed target and generator distributions, extending the connection to smoothed score matching beyond Gaussian kernels.
This provides a principled formulation of the field, but still requires a suitable conditional target distribution.
The original conditional drifting construction assumes access to multiple positive samples for each condition, as in class-conditional generation.
For instance-level cross-modal data, however, each source observation typically has only one observed target, because the paired measurement is taken once per unit: a CITE-seq cell yields a single RNA and a single protein profile before the assay destroys it \citep{stoeckius2017simultaneous,luecken2021sandbox}, a spatial-transcriptomics spot pairs one histology patch with one expression readout \citep{jaume2024hest}, and a caption in an image--text corpus is written for one photograph \citep{lin2014microsoft}.
The resulting empirical conditional is a point mass, even when the population conditional contains substantial variability.
Although a neural generator can share information across conditions, the empirical target supplied to the field still consists of a single observed partner.
This motivates borrowing target information from nearby source observations to construct a richer conditional target distribution.

We introduce \emph{cross-modal drifting} (CMD), a framework that trains a generator to sample one modality conditioned on a paired observation of another, producing each sample with a single network evaluation (one NFE).
Using fixed modality-specific representations, CMD assigns distance-based weights to nearby source observations and transfers those weights to their paired targets.
The resulting weighted empirical distribution serves as a proxy for the unavailable conditional law.
This construction assumes that nearby source representations have similar conditional target distributions.
Samples from the proxy and the current generator define a conditional drift field.
We evaluate both the original drifting field and kernel-gradient drifting \citep{esteban2026kernel}.
The proxy can optionally be smoothed using local target-space covariances inspired by Carr\'e du champ constructions \citep{jones2024diffusion,bamberger2026carre}.
The generator learns from this geometry during training and requires neither neighborhood retrieval nor drift computation at inference.
Its training target remains a finite-sample approximation to the unknown population conditional.

Our main contributions are (1) a conditional target proxy for paired data that transfers source-neighborhood weights to paired targets, optionally smoothed by local target covariance; (2) the integration of this proxy with original and kernel-gradient drifting to train one-NFE conditional generators; and (3) an evaluation on two synthetic tasks with known conditional laws, and two paired biological benchmarks, with component ablations and a cost analysis.
KGD with the CDC-smoothed proxy achieves the lowest mean Energy Score on BMMC, while original drifting with the same proxy construction does so on HEST-IDC.
CMD variants also remain strong as synthetic ambient dimension
increases, trading more expensive training for one-evaluation sampling.

\section{Background}
\label{sec:background}

\subsection{Drifting models}
\label{sec:background-drifting}
Let $P_{\epsilon}$ be a simple prior distribution and let $G_{\theta}$ be a generator inducing the pushforward distribution $Q_\theta=(G_\theta)_{\#}P_\epsilon$ on the sample space $\mathcal{Z}$.
Given a target distribution $P$, Drifting Models \citep{deng2026generative} evolve $Q_{\theta}$ during training using an attractive-repulsive field.
For a generated sample $z$, the original construction defines

\begin{align}
V_{P}^{+}(z)
&=
\frac{
    \mathbb{E}_{Z^{+}\sim P}
    \left[k(z,Z^{+})(Z^{+}-z)\right]
}{
    \mathbb{E}_{Z^{+}\sim P}
    \left[k(z,Z^{+})\right]
},
&
V_{Q_{\theta}}^{-}(z)
&=
\frac{
    \mathbb{E}_{Z^{-}\sim Q_{\theta}}
    \left[k(z,Z^{-})(Z^{-}-z)\right]
}{
    \mathbb{E}_{Z^{-}\sim Q_{\theta}}
    \left[k(z,Z^{-})\right]
}.
\end{align}

The resulting drift field combines these two terms as
\(
V_{P,Q_\theta}(z)
=
V_P^{+}(z)-V_{Q_\theta}^{-}(z),
\)
where \(k\) is a positive similarity kernel.
The positive term attracts generated samples toward the target distribution, whereas subtracting the negative term repels them from regions already occupied by the generator.
The practical reference baseline additionally uses the affinity and normalization operations described in Appendices~A.1 and~A.6 of \citet{deng2026generative}.

Given \(z=G_\theta(\epsilon)\), Drifting Models optimize
\begin{equation}
\mathcal{L}_{\mathrm{drift}}(\theta)
=
\mathbb{E}_{\epsilon\sim P_\epsilon}
\left[
    \left\|
        z
        -
        \operatorname{sg}\!\left[
            z+\eta V_{P,Q_\theta}(z)
        \right]
    \right\|_2^2
\right],
\label{eq:drifting-loss}
\end{equation}
where \(\eta>0\) controls the drift magnitude and \(\operatorname{sg}\) denotes the stop-gradient operator \citep{van2017neural}, used here to freeze the regression target during each update \citep{chen2021exploring,song2024improved}.
Although the numerical value of this objective is \(\eta^2\mathbb{E}_{\epsilon\sim P_\epsilon} [\|V_{P,Q_\theta}(G_\theta(\epsilon))\|_2^2]\), the stop-gradient construction ensures that gradients are propagated through the generated sample rather than through the target field.
In the conditional setting, the same procedure is applied to \(P(\cdot\mid c)\) and \(Q_\theta(\cdot\mid c)\) for each condition \(c\), with positive samples drawn from \(P(\cdot\mid c)\).
The original class-conditional implementation therefore relies on conditions shared by multiple observations.

\subsection{Kernel-gradient drifting}
\label{sec:background-kgd}
Kernel-Gradient Drifting (KGD), introduced by \citet{esteban2026kernel}, replaces the displacement-weighted field above with a field constructed from kernel gradients.
Let \(k(z,z')\) be a positive normalized kernel whose gradient \(\nabla_z k(z,z')\) is well defined.
Smoothing the target and generator distributions with \(k\) produces the densities

\begin{equation}
p_k(z)
=
\mathbb{E}_{Z^{+}\sim P}
\left[k(z,Z^{+})\right],
\qquad
q_{\theta,k}(z)
=
\mathbb{E}_{Z^{-}\sim Q_\theta}
\left[k(z,Z^{-})\right].
\label{eq:kernel-smoothed-densities}
\end{equation}

Under standard regularity conditions that allow differentiation and expectation to be interchanged, the kernel-gradient field satisfies
% NOTE to self, cause this is too much for my small brain: interchanging differentiation and expectation means that
% \nabla_z \mathbb{E}_{Z\sim P}[k(z,Z)]
% =
% \mathbb{E}_{Z\sim P}[\nabla_z k(z,Z)].
% In words, differentiating the average kernel value is equivalent to
% averaging the individual kernel gradients. This step yields the
% score identity below and requires standard differentiation-under-the-
% integral conditions, such as an integrable bound on the kernel gradient.
\begin{align}
V^{\nabla}_{P,Q_\theta}(z)
&=
\frac{
    \mathbb{E}_{Z^{+}\sim P}
    \left[\nabla_z k(z,Z^{+})\right]
}{
    \mathbb{E}_{Z^{+}\sim P}
    \left[k(z,Z^{+})\right]
}
-
\frac{
    \mathbb{E}_{Z^{-}\sim Q_\theta}
    \left[\nabla_z k(z,Z^{-})\right]
}{
    \mathbb{E}_{Z^{-}\sim Q_\theta}
    \left[k(z,Z^{-})\right]
}
\notag%\\
=
\nabla_z\log p_k(z)
-
\nabla_z\log q_{\theta,k}(z)
\notag.
\label{eq:kernel-gradient-field}
\end{align}
Thus, the attraction and repulsion terms are respectively the score functions of the kernel-smoothed target and generator distributions.
Kernel-gradient drifting uses the loss in \Eqref{eq:drifting-loss}, replacing \(V_{P,Q_\theta}\) with \(V^{\nabla}_{P,Q_\theta}\).

\citet{esteban2026kernel} shows that, if \(k\) is characteristic, meaning that the smoothing map \(P\mapsto p_k\) is injective, then a field that vanishes everywhere identifies the underlying distributions:
\begin{equation}
V^{\nabla}_{P,Q_\theta}(z)=0
\quad
\text{for all } z\in\mathcal{Z}
\quad\Longrightarrow\quad
P=Q_\theta.
\label{eq:kernel-gradient-identifiability}
\end{equation}
This guarantee, however, is relative to the target distribution supplied to the field: if that target is itself an approximation, a vanishing field implies equality with the approximation, not with the distribution it stands in for.

\section{Cross-modal drifting}
\label{sec:cm-drifting}

Cross-modal drifting (CMD) extends drifting to paired cross-modal data in which conditioning observations are typically unique.
For each source observation, CMD constructs a local empirical approximation to its conditional target distribution and trains a one-pass conditional generator against this proxy.

\subsection{Conditional distributions from paired observations}

Let
\(
\mathcal{D}
=
\left\{(x_i,y_i)\right\}_{i=1}^{N}
\)
be paired observations from source and target modalities.
Fixed representation maps \(\phi_{\mathrm{s}}\) and
\(\phi_{\mathrm{t}}\) produce
\[
u_i=\phi_{\mathrm{s}}(x_i)\in\mathcal{U},
\qquad
z_i=\phi_{\mathrm{t}}(y_i)\in\mathcal{Z}.
\]
These maps may be pretrained or fitted on the training data, but remain fixed while the generator is trained.
The source representation \(u_i\) provides the condition, whereas \(z_i\) is the target representation to be generated.
Let \(U\) and \(Z\) denote the corresponding population random variables.
For a source query \(u_q\), let
\(
P_q = P(Z\mid U=u_q)
\)
denote the population conditional distribution of the target representation \(Z\).
CMD learns a conditional generator \(G_\theta(\epsilon,u_q)\), with \(\epsilon\sim P_\epsilon\), whose induced distribution is denoted by \(Q_{\theta,q}\). The population objective is to make \(Q_{\theta,q}\) approximate \(P_q\).

In paired datasets, however, an observed source \(u_q\) is often
associated with only one target \(z_q\). Without sharing information across
conditions, its empirical conditional distribution is therefore the
singleton
\(
\widehat{P}^{\,\mathrm{sing}}_q
=
\delta_{z_q},
\)
where \(\delta_{z_q}\) denotes a point mass at \(z_q\).
A single paired target is only one realization from \(P_q\) and cannot, by itself, characterize its dispersion or possible multimodal structure.
To construct a richer  target, we assume that nearby source representations have similar conditional target distributions and use their paired targets to form a local empirical proxy for \(P_q\).
To this end, let \(\mathcal{B}_q\) denote the eligible training reference bank for query \(q\). CMD replaces the singleton with the weighted empirical proxy
\begin{equation}
\widehat{P}_q
=
\sum_{i\in\mathcal{B}_q}
w_{qi}\,\delta_{z_i},
\qquad
w_{qi}\geq 0,
\qquad
\sum_{i\in\mathcal{B}_q}w_{qi}=1.
\label{eq:conditional-proxy}
\end{equation}
For a fixed selected breadth \(M\), the weights depend only on distances between the query’s source representation and those of the training observations, as described next.

CMD treats \(\widehat{P}_q\) as the target distribution of its conditional
drift field. 
We do not assume that \(\widehat{P}_q=P_q\) at finite sample size; the quality of this approximation depends on how well the source representation preserves target-relevant structure, how smoothly \(P(Z\mid U)\) varies in that representation, and how densely the reference data cover the relevant source space.
Accordingly, the identifiability result in \Eqref{eq:kernel-gradient-identifiability} concerns \(Q_{\theta,q}=\widehat{P}_q\) at a zero-drift equilibrium, rather than equality with the unknown population conditional \(P_q\).

\subsection{Source-neighborhood weighting}
\label{sec:source-neighborhood}

For each query \(u_q\), CMD retrieves the nearest eligible source representations from the reference bank \(\mathcal{B}_q\).
Let \(\mathcal{M}\) be the candidate grid for the effective-neighborhood-size hyperparameter \(M\), which we call the proxy breadth, and let \(M_{\max}=\max\mathcal{M}\).
We use a candidate budget
\(
L=\max\{256,4M_{\max}\}
\)
and retain the
\(
L_q=\min\{L,|\mathcal{B}_q|\}
\)
nearest eligible references under the source-space distance \(d_{\mathcal{U}}\).
Their indices form the candidate set \(\mathcal{C}_q\subseteq\mathcal{B}_q\).
The truncation to \(\mathcal{C}_q\) is computational; the statistical breadth of the proxy is controlled separately by \(M\).
Both candidate retrieval and weighting use only source representations.
Once \(M\) is fixed, we assign sampling probabilities to the training targets based solely on distances between their paired source representations and the query’s source representation.

Within \(\mathcal{C}_q\), CMD assigns Gaussian distance weights, equivalently applying a softmax to the negative squared source distances,
\begin{equation}
w_{qi}(\tau_q)
=
\frac{
    \exp\!\left(
        -\dfrac{d_{\mathcal{U}}(u_q,u_i)^2}{2\tau_q^2}
    \right)
}{
    \displaystyle
    \sum_{j\in\mathcal{C}_q}
    \exp\!\left(
        -\dfrac{d_{\mathcal{U}}(u_q,u_j)^2}{2\tau_q^2}
    \right)
},
\qquad
i\in\mathcal{C}_q,
\label{eq:source-neighborhood-weights}
\end{equation}
and sets \(w_{qi}=0\) for every \(i\in\mathcal{B}_q\) such that \(i\notin\mathcal{C}_q\).
Here, \(\tau_q>0\) is a query-specific source-space scale.
Smaller values concentrate the weights on the closest references, whereas larger values distribute mass more evenly across the candidate set.

Rather than selecting \(\tau_q\) as a separate hyperparameter for every query, we quantify the concentration of \(w_q\) using the Kish effective sample size \citep{akinshin2023weighted}, which we interpret here as the effective neighborhood size:
\begin{equation}
N_{\mathrm{eff}}(w_q)
=
\frac{1}{
    \displaystyle\sum_{i\in\mathcal{C}_q}w_{qi}^{\,2}
}.
\label{eq:effective-neighborhood-size}
\end{equation} % this is a standard effective sample size measure for normalized weights. N_eff approximates how many neighbors meaningfully contribute to the proxy. It equals 1 when one neighbor has all the weight and equals m when m neighbors share the weight equally.
For a shared candidate value \(M\in\mathcal{M}\), we calibrate \(\tau_q\) independently for each query so that
\(\
N_{\mathrm{eff}}\!\left(w_q(\tau_q)\right)=M,
\)
or the closest feasible value when exact equality cannot be attained.
Thus, \(M\) has a common interpretation across queries, while \(\tau_q\) adjusts to the query-specific distribution of source distances.
Since each candidate source representation \(u_i\) is paired with a target representation \(z_i\), the source-derived weight \(w_{qi}\) becomes the weight of \(z_i\) in the empirical proxy \(\widehat{P}_q\) defined in
\Eqref{eq:conditional-proxy}.

We select \(M\) before training the generator.
We first hold out a validation split from the training data; the remainder is the inner-training set, and the held-out pairs are the inner-validation set.
For each candidate value, we construct the proxies \(\widehat{P}_q^{(M)}\) using only the inner-training reference bank and evaluate them against the paired inner-validation targets using the energy score in the target evaluation space.
We select the value with the lowest mean validation score, choosing the smaller \(M\) in the event of an exact tie.
After selecting the breadth, we freeze the candidate sets and weights built from inner training. 
The validation observations remain excluded from generator training and the reference bank.

\subsection{Conditional drift construction}
\label{sec:conditional-drift}

For each query $u_q$, let $s=1,\ldots,S$ index the positive samples and $r=1,\ldots,R$ index the generated particles. 
We draw
\begin{equation}
    z^+_{qs}
    \overset{\mathrm{iid}}{\sim}
    \widehat{P}_q,
    \qquad
    \widehat{z}_{qr}
    =
    G_\theta(\epsilon_{qr},u_q),
    \qquad
    \epsilon_{qr}
    \overset{\mathrm{iid}}{\sim}
    P_\epsilon.
\end{equation}

Thus, $\{z^+_{qs}\}_{s=1}^S$ approximates $\widehat{P}_q$, while $\{\widehat{z}_{qr}\}_{r=1}^R$ approximates $Q_{\theta,q}$.
These two query-specific ensembles provide Monte Carlo approximations of the attraction under $\widehat{P}_q$ and the repulsion under $Q_{\theta,q}$.
The resulting field is evaluated at each $\widehat{z}_{qr}$, excluding that particle itself from the repulsion estimate.
Because the positive samples are already drawn according to $w_{qi}$, the weights are not applied again.
Sampling instead of summing over the complete candidate set bounds the computational cost and also applies to the CDC-smoothed proxy introduced below.

The Reference Drifting variants apply the original field to the same proxy positives, using the settings in Appendix~\ref{app:training-model-selection}.
For the KGD-based CMD variants, we use a fixed-bandwidth Matérn-$3/2$ kernel \citep{williams2006gaussian}. 
Let $d(z,z')$ denote the Euclidean distance between two target representations. 
The kernel is
\begin{equation}
    k_h(z,z')
    =
    \left(
        1+\frac{\sqrt{3}\,d(z,z')}{h}
    \right)
    \exp\left(
        -\frac{\sqrt{3}\,d(z,z')}{h}
    \right),
\end{equation}
where \(h\) is calibrated once from inner-training target distances (Appendix~\ref{app:training-model-selection}) and held fixed across all KGD-based variants.
This is the conventional unit-amplitude parameterization, for which $k_h(z,z)=1$.
The unit-integral rescaling used in the kernel-smoothed density interpretation is omitted because its multiplicative factor cancels from each normalized kernel-gradient ratio and therefore leaves the drift field unchanged. 
The rescaling and this cancellation are derived in Appendix~\ref{app:kernel-normalization}.

Let $\widehat{p}_{q,h}$ and $q_{\theta,q,h}$ denote the kernel-smoothed densities of $\widehat{P}_q$ and $Q_{\theta,q}$. The corresponding population field satisfies
\begin{align}
    V^\nabla_{q,h}(z)
    &=
    \nabla_z \log \widehat{p}_{q,h}(z)
    -
    \nabla_z \log q_{\theta,q,h}(z)
    \notag
    =
    \nabla_z \log
    \frac{\widehat{p}_{q,h}(z)}
         {q_{\theta,q,h}(z)}.
\end{align}

For the fixed-bandwidth Matérn kernel, an exact field that vanishes everywhere identifies equality between \(Q_{\theta,q}\) and the supplied proxy \(\widehat P_q\), under the conditions stated in Appendix~\ref{app:kgd-identifiability}.

As an optional geometry-aware regularization, CMD replaces the discrete positive-sample distribution \(\widehat P_q\) with a geometry-aware smoothing inspired by CDC-FM. 
Using only the training-target representations, we estimate a positive semidefinite local covariance \(\Gamma_i^\star\) (see Appendix \ref{app:cdc-covariance}) around each \(z_i\) and define

\[
\widehat P_q^{\mathrm{CDC}}
=
\sum_{i\in\mathcal C_q}
w_{qi}\,
\mathcal N\!\left(z_i,\Gamma_i^\star\right).
\]

This construction preserves the source-derived mixture weights \(w_{qi}\), while replacing each point mass at \(z_i\) with a possibly degenerate Gaussian component aligned with the local target-space geometry. 
Positive samples are obtained by first selecting \(i\) with probability \(w_{qi}\) and then drawing \(z^+\sim\mathcal N(z_i,\Gamma_i^\star)\).
When \(\Gamma_i^\star=0\) for every \(i\), the construction reduces to the original discrete proxy. 
The covariances describe local target-space geometry and are not assumed to equal the conditional covariance of \(P_q\). 
Their estimation, maximum supported rank, and scaling are detailed in Appendix~\ref{app:cdc-covariance}.
The variable-bandwidth Gaussian kernel of Appendix~\ref{app:cdc-covariance} is used only to estimate these covariances; the drifting field continues to use the fixed-bandwidth Mat\'ern-\(3/2\) kernel.

CDC smoothing changes the positive distribution but not the kernel-gradient operation.
For a sampled positive \(z^+\), the field differentiates \(k_h(z,z^+)\) with respect to the generated evaluation point \(z\), while treating \(z^+\) and the precomputed covariance \(\Gamma_i^\star\) as fixed. 
Defining the kernel smoother

\[
\widehat p_{q,h}^{\mathrm{CDC}}(z)
=
\mathbb E_{Z^+\sim\widehat P_q^{\mathrm{CDC}}}
\left[k_h(z,Z^+)\right],
\]

the population field satisfies

\[
V_{q,h}^{\nabla,\mathrm{CDC}}(z)
=
\nabla_z\log\widehat p_{q,h}^{\mathrm{CDC}}(z)
-
\nabla_z\log q_{\theta,q,h}(z).
\]

Appendix \ref{app:kgd-identifiability} extends KGD identifiability to distributions without densities.
It follows that a CDC field vanishing everywhere implies \(Q_{\theta,q}=\widehat P_q^{\mathrm{CDC}}\).

CMD optimizes the drifting loss from Section~\ref{sec:background} using the estimated conditional field.
We calibrate the drift multiplier \(\eta\) once per run, using the bandwidth and initial field magnitudes on inner-training observations, and keep it fixed throughout optimization (Appendix~\ref{app:training-model-selection}).
At inference, neither the proxy nor the drift field is required: a conditional sample is generated in one neural function evaluation as $\widehat{z}=G_\theta(\epsilon,u)$, followed, when needed, by the fixed inverse representation map or target decoder.

\section{Experiments}
\label{sec:experiments}

\begin{figure}[t]
  \centering
  \includegraphics[width=0.9\textwidth]{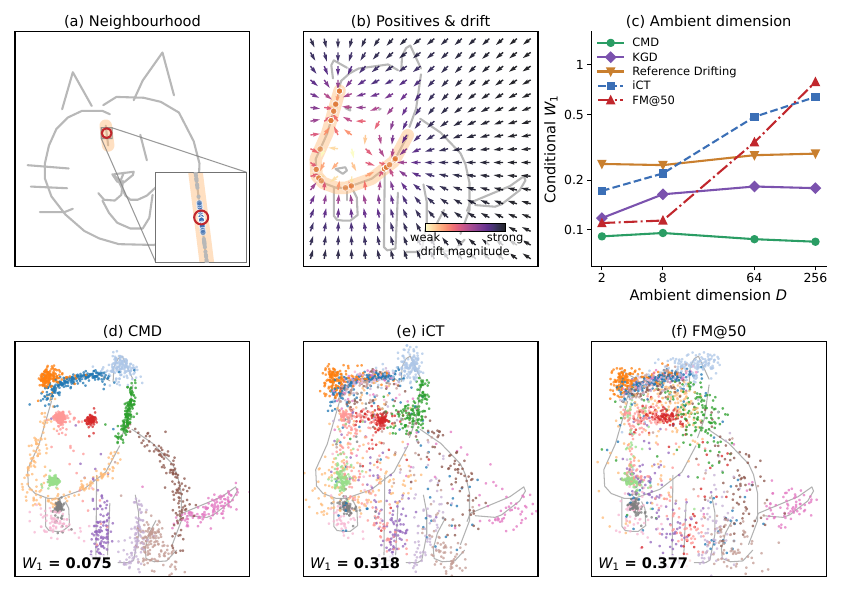}
\caption{Cat$\to$dog stroke transport on two Quick, Draw!\ sketches
\citep{googlequickdraw}: a point on cat stroke $k$ is paired with a
uniform draw along dog stroke $k$ (Appendix~\ref{app:sketch}).
\textbf{(a)}~A query (ring) on the highlighted stroke and its
16 nearest eligible training sources (inset, blue).
The full proxy uses $L_q{=}512$ candidates with effective
neighborhood size $M{=}16$.
\textbf{(b)}~Their paired targets (orange) cover the matching dog
stroke. Arrows show weighted kernel attraction toward these
displayed targets, coloured by magnitude.
\textbf{(c)}~Conditional $W_1$ as the planar task is embedded
isometrically in $D$ dimensions (mean of three seeds, solid lines
denote drifting methods).
\textbf{(d)--(f)}~Test samples at $D{=}64$ (one seed), projected
to the plane and coloured by source stroke
(Fig.~\ref{fig:sketch_strokes}). FM@50 uses 50 steps.}
  \label{fig:sketch_killer}
\end{figure}

Our experiments address how the field construction, the source-neighborhood proxy, and target covariance affect conditional generation.
We compare CMD variants with existing generative objectives and assess their preparation, training, and inference costs.
Component ablations use the conditional-circle task and BMMC RNA-to-protein generation.
The comparison with existing objectives adds sketch-derived conditional generation and HEST-IDC.

\subsection{Experimental setup}
\label{sec:experimental-setup}

We evaluate two synthetic tasks with known conditional laws, BMMC CITE-seq RNA-to-protein generation \citep{luecken2021sandbox}, and HEST-IDC histology-to-gene-expression generation \citep{jaume2024hest}.
Within each dataset, neural methods share the backbone configuration, conditioning information, and validation protocol, with method-specific training objectives and target constructions.
Generator hyperparameters are fixed or set heuristically.
Each neural method is trained once per seed or fold, and validation Energy Score (ES) selects the exponential-moving-average (EMA) checkpoint without refitting.

ES is our primary metric: generative models aim to recover conditional distributions, and predictive-mean metrics cannot separate distributions that share a mean but differ in spread.
ES is strictly proper on distributions with finite first moment, so its expectation is minimized only by the true conditional \citep{gneiting2007strictly}, and it is estimable from generated samples and a single observed target per query.
On the biological tasks we also report Pearson correlation of the predictive mean.
The synthetic tasks provide multiple oracle targets per condition, which we use to estimate the conditional Wasserstein-1 distance \citep{gabriel2019computational} and to compare single-observation with oracle-averaged ES.
Appendix~\ref{app:experiments} provides the protocols.

\subsection{Ablation study}
\label{sec:ablation}

We compare Reference Drifting (A), KGD (B), and KGD augmented with CDC smoothing (C), the source-neighborhood proxy (D), or both (E). 
Table~\ref{tab:component_ablation} reports the circle and BMMC ablations.
Appendix~\ref{app:synthetic} provides the circle construction and protocol.
Section~\ref{sec:more_abl} extends this comparison to CMD variants using the original drifting field and to direct sampling from the proxy.

\paragraph{Circle conditional recovery.}
Each source lies on the unit circle, and its target is obtained
by an angular shift sampled uniformly from either \([-1,-0.5]\)
or \([0.5,1]\) radians, choosing the interval with equal probability
(Figure~\ref{fig:mechanism}).
Training and validation reveal one target per source, whereas
repeated independent draws at held-out sources enable oracle
evaluation of the conditional distribution.
Appendix~\ref{app:synthetic} provides the full construction.

\begin{table}[t]
\centering
\footnotesize
\setlength{\tabcolsep}{4pt}
\begin{tabular}{@{}lrrrr@{}}
\toprule
& \multicolumn{2}{c}{(a) Synthetic circle ($D=2$)}
& \multicolumn{2}{c}{(b) BMMC CITE-seq} \\
\cmidrule(lr){2-3}\cmidrule(l){4-5}
Method
& $W_1\downarrow$
& ES$_{\mathrm{single}}\downarrow$
& ES$\downarrow$
& Pearson$\uparrow$ \\
\midrule
A: Reference Drifting & $0.217\pm0.041$ & $0.405\pm0.011$ & $8.300\pm0.031$ & $0.871\pm0.001$ \\
B: KGD & $0.490\pm0.001$ & $0.463\pm0.006$ & $6.855\pm0.018$ & $0.882\pm0.000$ \\
C: KGD + CDC & $0.491\pm0.001$ & $0.463\pm0.007$ & $6.789\pm0.028$ & $\mathbf{0.882\pm0.001}$ \\
D: KGD + proxy & $0.187\pm0.013$ & $\mathbf{0.393\pm0.006}$ & $6.611\pm0.009$ & $0.877\pm0.000$ \\
E: KGD + proxy + CDC & $\mathbf{0.186\pm0.008}$ & $0.394\pm0.006$ & $\mathbf{6.547\pm0.009}$ & $0.877\pm0.000$ \\
\bottomrule
\end{tabular}
\caption{Component ablation: (a) synthetic circle with source and target dimension
$D=2$ and 512 training pairs per replicate; (b) BMMC CITE-seq. Test
performance is mean $\pm$ sample standard deviation across three replicates; bold
marks the best unrounded mean within each column, without a significance claim.
Synthetic $W_1$ uses an independent oracle ensemble, while ES uses one observed
target per condition. Evaluation and synthetic protocols appear in
Appendices~\ref{app:evaluation} and~\ref{app:synthetic}.}
\label{tab:component_ablation}
\end{table}

\paragraph{Why single-observation ES.}
In BMMC, each source is paired with only one observed target, so the true conditional distribution cannot be represented empirically at that source.
A Wasserstein distance computed against this single observation would measure distance to the point mass \({\widehat{P}^{\,\mathrm{sing}}_q=\delta_{z_q}}\) rather than to the unknown conditional law \(P_q\).
Even after averaging across test pairs, this objective can be minimized by collapsing the prediction onto a conditional geometric median and therefore does not identify the full conditional distribution.
ES remains estimable from samples of \(Q_{\theta,q}\) and the one observed target \(z_q\) because it combines sample-to-target distances with a sample-to-sample term that accounts for predictive dispersion.
Its expected value is uniquely minimized by the true conditional distribution, making it a strictly proper distributional score \citep{gneiting2007strictly}. 

The circle experiment provides a controlled validation of this evaluation strategy.
In panel (a), oracle Wasserstein distance and single-observation ES both place D and E ahead of A–C, differing only in their ordering of D and E.
Across the higher-dimensional experiments, Wasserstein distance, single-observation ES, and oracle-averaged ES again identify D and E as the leading variants.
Thus, the substantive component conclusion is stable across the three criteria, even though their finite-sample rankings need not coincide exactly.

\paragraph{BMMC.}
KGD reduces ES by 17.4\% relative to Reference Drifting.
Adding the source-neighborhood proxy yields a further 3.5-3.6\% reduction, with or without CDC, while CDC contributes approximately 1\% in either setting.
KGD with the proxy and CDC (E) achieves the lowest mean ES, 21.1\% below Reference Drifting and 4.5\% below KGD.
Pearson correlation, the supporting metric that sees the predictive mean but not the conditional spread (Appendix~\ref{app:evaluation}), ranks B and C highest, with E still above Reference Drifting.

\subsection{Main results}
\label{sec:main}

\begin{table}[!htbp]
\centering
\footnotesize
\setlength{\tabcolsep}{3.5pt}
\renewcommand{\arraystretch}{1.06}
\begin{tabular*}{\linewidth}{@{\extracolsep{\fill}}lcrrrr@{}}
\toprule
& & \multicolumn{2}{c}{BMMC CITE-seq}
& \multicolumn{2}{c}{HEST-IDC} \\
\cmidrule(lr){3-4}\cmidrule(l){5-6}
Method & NFE
& ES$\downarrow$ & Pearson$\uparrow$
& ES$\downarrow$ & Pearson$\uparrow$ \\
\midrule
FM
& 50 & $6.965\pm0.043$ & $0.882\pm0.000$
& $6.768\pm1.427$ & $0.532\pm0.099$ \\
CDC-FM
& 50 & $6.938\pm0.124$ & $0.870\pm0.010$
& $6.528\pm1.468$ & $0.512\pm0.084$ \\
MeanFlow
& 1 & $7.172\pm0.049$ & $0.876\pm0.002$
& $7.120\pm1.643$ & $\mathbf{0.546\pm0.093}$ \\
iMeanFlow
& 1 & $7.128\pm0.038$ & $0.878\pm0.001$
& $6.956\pm1.598$ & $0.544\pm0.095$ \\
Shortcut & 1 & $7.004\pm0.124$ & $0.876\pm0.002$ & $7.066\pm1.332$ & $0.536\pm0.084$ \\
iCT
& 1 & $7.017\pm0.038$ & $0.881\pm0.002$
& $6.781\pm1.571$ & $0.537\pm0.100$ \\
\addlinespace[2pt]
Reference Drifting (A)
& 1 & $8.300\pm0.031$ & $0.871\pm0.001$
& $6.870\pm1.073$ & $0.508\pm0.094$ \\
KGD (B)
& 1 & $6.855\pm0.018$ & $\mathbf{0.882\pm0.000}$
& $6.620\pm1.223$ & $0.506\pm0.103$ \\
\textbf{KGD + proxy + CDC (E)}
& 1 & $\mathbf{6.547\pm0.009}$ & $0.877\pm0.000$
& $\mathbf{6.261 \pm 1.158}$ & $0.510 \pm 0.095$ \\
\bottomrule
\end{tabular*}
\caption{Biological benchmarks: mean $\pm$ SD over three training seeds (BMMC) or the four official outer folds (HEST-IDC; one run per method and fold).
Bold: best unrounded mean per column, without a significance claim.
BMMC rows A/B/E reuse Table~\ref{tab:component_ablation}(b); Appendices~\ref{app:bmmc} and~\ref{app:hest} give full flow-budget sweeps and per-run results.
ES is computed in each benchmark's reporting space and is not comparable across datasets.}
\label{tab:bmmc_hest_main}
\end{table}

Following the component study, we compare the KGD-based CMD configuration with CDC smoothing (E) against MeanFlow, iMeanFlow, Shortcut, iCT, FM and CDC-FM, retaining Reference Drifting and KGD as controls.
FM and CDC-FM are evaluated at 1, 20, and 50 neural function evaluations (NFE), reusing each trained checkpoint across these inference settings. 
The other methods use one NFE.

\paragraph{Synthetic dimension sweeps.}
Both synthetic tasks embed a planar process in $D$-dimensional space through fixed orthonormal maps, so distances and the conditional structure are identical at every $D$ (Appendices~\ref{app:synthetic} and~\ref{app:sketch}).
On the circle ($D\in\{64,\dots,512\}$, 512 training pairs), the KGD-based CMD variants D and E are the two strongest learned methods under conditional $W_1$ and both ES variants at every dimension.
At $D{=}512$, variant E reaches $W_1=0.346\pm0.051$ against $0.515\pm0.020$ for iCT, the strongest competing objective, while FM at 50 NFE rises from $0.633$ at $D{=}64$ to $19.625$, and CDC-FM reproduces FM wherever it completed ($D\le256$; Appendix~\ref{app:synthetic}).
This matches the difficulty of predicting high-dimensional noise or velocity with a fixed-width network noted by \citet{li2026back}, and supports the robustness of these CMD variants under our fixed architecture and budget.
On the sketch task (Figure~\ref{fig:sketch_killer}, where a cat stroke $j$ maps to a uniform point along dog stroke $j$, with 15 strokes and 5{,}000 pairs), variant E has the lowest mean $W_1$ at every $D\in\{2,8,64,256\}$ with one generator evaluation, staying between $0.084$ and $0.095$ while FM at 50 NFE degrades from $0.110$ to $0.788$.
Oracle-averaged ES agrees except at $D{=}8$, where FM leads.
Figure~\ref{fig:sketch_evolution} shows samples from variant E converging onto the target strokes over training at $D{=}2$.

\textbf{BMMC and HEST.}
Table~\ref{tab:bmmc_hest_main} compares nine methods on BMMC and HEST-IDC.
The complete experimental protocols are detailed in Appendices~\ref{app:bmmc} and~\ref{app:hest}.
Variant E achieves the lowest mean ES among the methods in this table on both benchmarks.
On BMMC, its ES is 5.6\% below CDC-FM and 6.0\% below FM at 50 NFE, and is lower than every competing method at every inference budget, for each corresponding seed.
On HEST, its ES is 11.4\% below Shortcut, 5.4\% below KGD, and 4.1\% below CDC-FM at 50 NFE.
It improves on KGD, Reference Drifting, and Shortcut in every HEST fold.
Among the methods in Table~\ref{tab:bmmc_hest_main}, E leads in three of four folds, while CDC-FM is best on the remaining fold.
Although increasing the flow inference budget improves ES on both datasets, neither flow baseline reaches E at 50 NFE.
CDC-FM's wider seed spread on BMMC reflects runs that early-stopped at very different training lengths (Appendix~\ref{app:bmmc}).
In contrast, the Pearson ordering differs.
Among these methods, KGD has the highest mean correlation on BMMC (\(0.8819\pm0.0004\)), whereas MeanFlow leads on HEST (\(0.5459\pm0.0929\)), with E obtaining \(0.8770\pm0.0002\) and \(0.5103\pm0.0954\), respectively.
The distributional-score gains therefore do not uniformly translate into better predictive means.
Section~\ref{sec:more_abl} extends the comparison to other CMD configurations, including Reference Drifting with the CDC-smoothed proxy, which achieves a lower mean ES on HEST-IDC.

\subsection{Computation cost}
\label{sec:cost}

% All costs are reported under one common metric: end-to-end training wall time divided by optimizer updates (Appendix~\ref{app:cost}).
Training cost is reported as wall-clock time per optimizer update, including validation and checkpointing, with measurement windows specified in Appendix~\ref{app:cost}.
% On BMMC it takes 28.6 minutes against 3.3--23.3 for every other method but CDC-FM (69.3), because the proxy positives make its update the most expensive of the drift family (8.6 vs.\ 1.0--7.0\,ms).
On BMMC, KGD with the proxy and CDC (E) takes 28.6 minutes, compared with 46.5 minutes for Reference Drifting with the proxy and 65.2 minutes with additional CDC smoothing.
On HEST-IDC, the fixed-window benchmark gives 469.1 ms per update for variant E, 483.4 for FM, and 535.6 for CDC-FM, including validation and checkpointing.
FM's optimization updates alone take 16.3 ms, compared with 459.6 ms for E, but its 50-NFE validation accounts for approximately 97\% of the measured window.
% Where CDC's gain is small, KGD-proxy (D) is the cheaper choice: dropping CDC cuts the update from 8.6 to 7.0\,ms on BMMC at a cost of 0.065 ES (6.547 vs.\ 6.612), and from 12.0 to 5.6\,ms on the 2-D circle at no cost ($W_1$ 0.187 vs.\ 0.186).
Within the KGD-based CMD variants, omitting CDC reduces per-update time from 13.6 to 8.6 ms on BMMC while increasing mean ES by 0.065, and from 12.0 to 5.6 ms on the 2-D circle while changing mean \(W_1\) from 0.186 to 0.187.
Another option is to activate CDC only in the later stages of training, so that fewer updates carry the covariance-based perturbation.
Whether this preserves the benefit of smoothing at a lower total cost remains to be investigated.

% Despite this higher training cost, CMD samples with a single generator evaluation and no auxiliary time or step-size input: $50\times$ fewer function evaluations than FM and CDC-FM at their strongest reported setting, with measured sampling time following suit (50 steps cost $46.4\times$ and $49.9\times$ one step of the same network on the circle and sketch).
All CMD variants retain one-evaluation sampling, without neighborhood retrieval or drift computation at inference.
This requires 50 times fewer network evaluations than FM and CDC-FM at their largest reported inference budget.
For the same flow model, 50-step sampling takes 46.4 times as long as one-step sampling on the circle and 49.9 times as long on the sketch.
% Among one-evaluation methods, cost does not separate the panel: auxiliary inputs leave network size essentially unchanged, and per-evaluation times differ less between methods than between replicates of one method (Appendix~\ref{app:cost}), so the comparison among them rests on sample quality.
Among one-NFE methods, backbone sizes are similar (Appendix~\ref{app:cost}), allowing sample quality to be
compared at the same network-evaluation budget.

\subsection{Direct proxy sampling and choice of drifting field}
\label{sec:more_abl}

We examine whether fitting a generator improves prediction over sampling directly from its conditional target proxy, and whether this benefit depends on the drifting field (Table~\ref{tab:proxy_comparison}).
The direct proxy samples paired training targets using the selected source-neighborhood weights.
Proxy + CDC additionally applies local covariance smoothing.
Both baselines reuse CMD’s frozen reference bank, selected breadth, target representations, and decoding maps, without training a neural generator.
All predictors use the same evaluation protocol and generate 64 samples per query.

\begin{table}[t]
\centering
\footnotesize
\setlength{\tabcolsep}{4pt}
\begin{tabular}{@{}lrrrr@{}}
\hline
& \multicolumn{2}{c}{BMMC}
& \multicolumn{2}{c}{HEST-IDC} \\
\cline{2-3}\cline{4-5}
Predictor
& ES $\downarrow$ & Pearson $\uparrow$
& ES $\downarrow$ & Pearson $\uparrow$ \\
\hline
Direct proxy
& $6.712 \pm 0.001$ & $0.876 \pm 0.000$
& $6.555 \pm 1.268$ & $0.519 \pm 0.097$ \\
Ref. Drifting + proxy
& $6.661 \pm 0.004$ & $\mathbf{0.878 \pm 0.000}$
& $6.401 \pm 1.258$ & $\mathbf{0.528 \pm 0.101}$ \\
KGD + proxy (D)
& $6.611 \pm 0.009$ & $0.877 \pm 0.000$
& $6.308 \pm 1.178$ & $0.520 \pm 0.088$ \\
Direct proxy + CDC
& $6.617 \pm 0.000$ & $0.876 \pm 0.000$
& $6.363 \pm 1.216$ & $0.516 \pm 0.098$ \\
Ref. Drifting + proxy + CDC
& $6.589 \pm 0.007$ & $0.877 \pm 0.000$
& $\mathbf{6.214 \pm 1.134}$ & $0.525 \pm 0.102$ \\
KGD + proxy + CDC (E)
& $\mathbf{6.547 \pm 0.009}$ & $0.877 \pm 0.000$
& $6.261 \pm 1.158$ & $0.510 \pm 0.095$ \\
\hline
\end{tabular}
\caption{Direct proxy sampling and learned generators using the same
proxy, evaluated with 64 samples per query.
The first three rows use the discrete proxy. The last three use
its CDC-smoothed version.
The source reference bank, selected breadth and, where applicable,
CDC geometry are shared within each data partition.
Ref. Drifting denotes Reference Drifting.
All learned generators use one NFE.
Values are mean $\pm$ sample standard deviation.
BMMC variability is over three sampling seeds for direct predictors
and three training seeds for learned generators.
HEST variability is over four outer folds.
Bold marks the best mean within this table, without a significance claim.}
\label{tab:proxy_comparison}
\end{table}

The proxies provide competitive conditional predictions, with CDC improving their mean ES on both datasets.
KGD with the proxy and CDC (E) further reduces mean ES relative to the smoothed proxy by 1.1\% on BMMC and 1.6\% on HEST-IDC.
Every BMMC run of E scores below every smoothed-proxy replicate, while E improves over the smoothed proxy in three of four HEST folds.
Generator fitting also helps without CDC, with KGD and the discrete proxy (D) reducing mean ES from 6.712 to 6.611 on BMMC and from 6.555 to 6.308 on HEST-IDC.
These results show that the proxy’s predictive score is not a performance ceiling for the learned generator.
% Pearson changes are small, favoring CMD among these predictors on BMMC and direct proxy sampling on HEST.

The benefit of the proxy also extends to the original drifting field.
Adding the discrete proxy to Reference Drifting reduces mean ES by 19.7\% on BMMC and 6.8\% on HEST-IDC relative to its observed-target configuration.
With the discrete proxy, KGD achieves lower mean ES than Reference Drifting on both datasets.
With CDC smoothing, KGD remains better on BMMC (6.547 versus 6.589), whereas Reference Drifting achieves the lowest mean ES on HEST-IDC (6.214 versus 6.261).
These comparisons support the conditional proxy as a useful component across both drifting fields, with the preferred field depending on the dataset and smoothing configuration.

\section{Conclusion}
\label{sec:conclusion}

Cross-modal drifting transfers source-neighborhood weights to paired targets and trains a one-evaluation generator using the resulting conditional proxy as the target for a drifting objective, with optional local covariance smoothing.
The KGD-based CMD variants perform strongly on both circle and sketch-derived conditional generation, including their ambient-dimensional extensions.
CMD variants achieve the lowest mean Energy Score on BMMC and HEST-IDC, using KGD and Reference Drifting, respectively, with CDC smoothing in both cases.
The component studies support constructing a conditional proxy from nearby paired observations, while the additional benefit of covariance smoothing varies across settings.
Training cost varies across CMD configurations.
At inference, the trained generator requires only one network evaluation, without neighborhood retrieval or drift computation.

CMD relies on source representations whose neighborhoods preserve conditional similarity and target representations whose geometry provides useful guidance for generation.
Understanding when these assumptions hold remains an important limitation and direction for further study.
Learning or adapting the representations jointly with the generator, and developing diagnostics of proxy quality before expensive training, are promising next steps.

\subsection*{AI usage statement}

In this work, we used generative AI tools to help write and debug code for our methods, synthetic data generation, and model training and evaluation.
We reviewed the generated code, revising it where necessary before incorporating it into our work.
Our implementation checks included code review, automated regression tests, and numerical consistency checks.
We also provide a VS Code debugger profile that accepts a training configuration file as its starting point for step-by-step inspection of the execution flow.
Additionally, we used generative AI for literature retrieval and discovery, drafting manuscript sections, improving readability, organizing the paper, and formatting references and LaTeX.

We executed the final experimental runs and handled dataset acquisition and preprocessing.
We made the final methodological and reporting decisions and take responsibility for all content of this work, including text, claims, or artifacts produced with the aid of generative AI.

\subsection*{Acknowledgments}
This work was supported by the SciLifeLab Strategic Research Area (SFO) program and the Chan Zuckerberg Initiative (grant DAF2021-225261).
Computational resources were provided on the Berzelius system funded by the Knut and Alice Wallenberg Foundation and operated by NAISS.

\bibliography{main_refs}
\bibliographystyle{iclr2027_conference}

\appendix
\section{Methodological details}
\label{app:methods}

\subsection{Source-neighborhood calibration}
\label{app:source-neighborhood-calibration}

The eligible reference bank \(\mathcal B_q\) contains inner-training observations only.
A training query excludes its own paired row. 
Validation and test queries retrieve exclusively from the inner-training bank.

During proxy-breadth selection, all candidates in the declared feasible grid \(\mathcal M\) share the source support budget \(L=\max\{256,4\max(\mathcal M)\}\), capped by the eligible bank size.
For each query, the candidate set contains its \(L_q\) nearest
eligible source representations.

For each candidate \(M\), we calibrate the query-specific scale \(\tau_q\) to match the effective neighborhood size \(N_{\mathrm{eff}}(w_q(\tau_q))\) to \(M\).
This quantity is non-decreasing in \(\tau_q\), tending to the number of candidates tied at the minimum distance as \(\tau_q\to0\) and to \(L_q\) as \(\tau_q\to\infty\).
We perform 60 bisection iterations in log-temperature over \([10^{-3}s_q,10^3s_q]\), where \(s_q\) is the median candidate distance, floored at \(10^{-12}\).
We retain the resulting weights and record the calibration as clipped when the realized effective neighborhood size differs from \(M\) by more than \(1\%\).

We select \(M\) by evaluating each weighted empirical proxy, before CDC smoothing, against the paired inner-validation target using the energy score in the dataset-specific validation space.
Scores are averaged within donors and then equally across donors for BMMC, within slides and then equally across slides for HEST, and across queries otherwise.
We choose the candidate with the lowest validation score, breaking exact ties in favor of the smaller value.

After selection, the breadth and inner-training bank remain fixed.
BMMC and the synthetic experiments retain the common selection support budget; HEST constructs its training proxies using \(L=\max\{256,4M\}\), capped by the eligible bank size.
The resulting training candidate sets and weights remain fixed
throughout optimization.
The candidate grid, selected breadth, support budget, and
proxy-score curve are recorded for each dataset or outer fold.
Validation and test targets never enter the reference bank or
its fitted geometry.

\subsection{Kernel normalization}
\label{app:kernel-normalization}

The KGD-based variants use the standard unit-amplitude
Mat\'ern-\(3/2\) kernel
\begin{equation}
k_h(z,z')
=
\left(
1+\frac{\sqrt{3}\lVert z-z'\rVert_2}{h}
\right)
\exp\left(
-\frac{\sqrt{3}\lVert z-z'\rVert_2}{h}
\right),
\end{equation}
where \(h>0\) is the fixed target-space bandwidth. This is the
usual covariance-kernel convention, under which \(k_h(z,z)=1\).
This convention fixes the kernel's peak value at one but does not impose a unit integral.
Consequently, its averages over a probability distribution require normalization to define a proper probability density.
As shown below, this normalization leaves CMD's normalized kernel-gradient field unchanged.

For every fixed \(h>0\), the unit-amplitude Mat\'ern-\(3/2\) kernel is strictly positive and decreases from one with distance \citep[p.~26]{gelfand2010handbook}, and it decays exponentially with distance \citep[Section~5.1]{porcu2024matern}, ensuring integrability in every finite dimension.
Because \(k_h\) depends on \((z,z')\) only through \(z-z'\), the substitution \(u=z-z'\) gives
\begin{equation}
m_{d_z,h}
=
\int_{\mathbb{R}^{d_z}} k_h(z,z')\,\mathrm{d}z
=
\int_{\mathbb{R}^{d_z}} \Bigl(1+\frac{\sqrt{3}\lVert u\rVert_2}{h}\Bigr)\exp\Bigl(-\frac{\sqrt{3}\lVert u\rVert_2}{h}\Bigr)\mathrm{d}u
\in(0,\infty),
\end{equation}
a constant that does not depend on \(z'\).
A unit-integral version is therefore
\begin{equation}
\bar{k}_h(z,z')
=
\frac{k_h(z,z')}{m_{d_z,h}},
\end{equation}
so that \(z\mapsto\mathbb{E}_{Z'\sim P}[\bar{k}_h(z,Z')]\) integrates to one for every probability distribution \(P\).

This rescaling does not affect CMD's normalized kernel-gradient field.
For any probability distribution \(P\),
\begin{equation}
\begin{aligned}
\frac{
\mathbb{E}_{Z'\sim P}
\left[\nabla_z\bar{k}_h(z,Z')\right]
}{
\mathbb{E}_{Z'\sim P}
\left[\bar{k}_h(z,Z')\right]
}
&=
\frac{
\mathbb{E}_{Z'\sim P}
\left[m_{d_z,h}^{-1}\nabla_z k_h(z,Z')\right]
}{
\mathbb{E}_{Z'\sim P}
\left[m_{d_z,h}^{-1}k_h(z,Z')\right]
}
=
\frac{
m_{d_z,h}^{-1}\mathbb{E}_{Z'\sim P}
\left[\nabla_z k_h(z,Z')\right]
}{
m_{d_z,h}^{-1}\mathbb{E}_{Z'\sim P}
\left[k_h(z,Z')\right]
}
\\
&=
\frac{
\mathbb{E}_{Z'\sim P}
\left[\nabla_z k_h(z,Z')\right]
}{
\mathbb{E}_{Z'\sim P}
\left[k_h(z,Z')\right]
}.
\end{aligned}
\end{equation}
The same holds for the target and generator terms, so the resulting drift is identical.

Accordingly, our KGD implementation uses the standard unit-amplitude Mat\'ern kernel.
Whenever its kernel averages are interpreted as smoothed probability densities, the unit-integral rescaling above is understood implicitly.
Its normalization constant need not be evaluated.

\subsection{KGD identifiability beyond distributions with densities}
\label{app:kgd-identifiability}

% The score identity and identifiability result in Propositions~3.1 and~3.3 of \citet{esteban2026kernel} are stated for distributions possessing densities, whereas CMD's targets are a discrete proxy \(\widehat{P}_q\) or, with CDC smoothing, a mixture of Gaussians whose covariances may be rank deficient; neither has a density.
The score identity and identifiability result in Propositions~3.1 and~3.3 of \citet{esteban2026kernel} are stated for distributions possessing densities with respect to Lebesgue measure.
For the fixed-bandwidth Mat\'ern-\(3/2\) kernel used by the KGD-based CMD variants, we give the corresponding results for arbitrary Borel probability measures, covering both the discrete proxy \(\widehat P_q\) and its CDC-smoothed version \(\widehat P_q^{\mathrm{CDC}}\).
Both ingredients of the KGD argument nonetheless remain available for such targets under the fixed-bandwidth Mat\'ern-\(3/2\) kernel.
First, its kernel smoother \(p_h(z)=\mathbb{E}_{Z'\sim P}[k_h(z,Z')]\) is strictly positive (Appendix~\ref{app:kernel-normalization}), and the Mat\'ern kernel satisfies the integrability and differentiability conditions under which the gradient of a kernel mean can be taken inside the expectation \citep[Assumption~1 and Lemma~B.1]{chen2025stationary}, so the kernel-gradient field equals the score difference \(\nabla_z\log p_h-\nabla_z\log q_h\) for arbitrary Borel probability measures \(P\) and \(Q\).
Second, the Mat\'ern kernel is characteristic \citep[Section~3.2]{sriperumbudur2010hilbert}, so equality of the smoothers implies \(P=Q\) \citep[Proposition~3.3]{esteban2026kernel}.
Consequently, if the KGD field for the CDC-smoothed proxy
vanishes everywhere, then \(Q_{\theta,q}=\widehat{P}_q^{\mathrm{CDC}}\).
We defer a self-contained proof to a longer version of this work.

This is an identifiability statement for the exact distribution-level field.
It does not guarantee convergence of generator training or equality for a finite Monte Carlo estimate of the field.

\subsection{CDC covariance estimation}
\label{app:cdc-covariance}

We estimate local covariance in the drifting-feature space using only inner-training targets, following the variable-bandwidth construction of \citet{bamberger2026carre}.
For each target \(z_i\), the neighborhood \(\mathcal N_i\) contains \(z_i\) and up to \(k_{\mathrm{cdc}}-1\) nearest training targets whose representations differ from \(z_i\).
The Gaussian bandwidth at each target is its distance to the \(k_{\mathrm{bw}}\)-th nearest such neighbor.
We normalize the Gaussian weights within each neighborhood to obtain transition probabilities \(P_{ij}\), following \citet[Eq.~(11)]{bamberger2026carre}.
We compute
\[
m_i=\sum_{j\in\mathcal N_i}P_{ij}z_j,
\qquad
\Gamma_i=\sum_{j\in\mathcal N_i}
P_{ij}(z_j-m_i)(z_j-m_i)^\top.
\]

We retain the full supported covariance rank, at most \(\min\{d_z,|\mathcal N_i|-1\}\), without additional eigenvalue thresholding.
To limit the perturbation magnitude, let \(r_i\) denote the distance from \(z_i\) to its nearest training target, excluding itself and any identical target feature vectors, and let \(b_{0.9}\) be the 90th percentile of \(r_i^2/9\) over inner-training.
For \(\lambda_{\max}(\Gamma_i)>0\), we use
\[
c_i
=
\min\!\left\{
1,\,
\frac{\min\{r_i^2/9,b_{0.9}\}}
     {\lambda_{\max}(\Gamma_i)}
\right\},
\qquad
\Gamma_i^\star=\gamma\,c_i\,\Gamma_i,
\quad \gamma=0.5,
\]
where \(\lambda_{\max}(\Gamma_i)\) denotes the largest eigenvalue of the local covariance matrix \(\Gamma_i\).
This adapts the nearest-neighbor scaling heuristic of \citet[Eq.~33]{bamberger2026carre}.
The local variance bound \(r_i^2/9\) follows a three-standard-deviation rule: limiting the largest directional standard deviation to \(r_i/3\) places three standard deviations within the nearest-neighbor distance.
This is a directional heuristic, not a guarantee that the full multidimensional perturbation remains within that radius.
The global cap \(b_{0.9}\) prevents unusually isolated targets from receiving excessive noise.
Because it is a percentile of squared distances divided by nine, it already has variance units and is applied without further squaring.

The outer minimum with one restricts \(c_i\) to downscaling: we reduce \(\Gamma_i\) when its largest eigenvalue exceeds \(r_i^2/9\) or \(b_{0.9}\).
If instead \(\lambda_{\max}(\Gamma_i)\leq\min\{r_i^2/9,b_{0.9}\}\), we set \(c_i=1\), leaving the covariance unchanged before applying the global factor \(\gamma\).
Thus, the local rescaling limits the Gaussian spread: it can make the Gaussian narrower, but never wider.
For illustration, suppose
\[
\lambda_{\max}(\Gamma_i)=0.01,
\qquad
\min\{r_i^2/9,b_{0.9}\}=0.04.
\]
Without the outer minimum with one, the scaling factor would be
\(c_i=0.04/0.01=4\).
The local rescaling \(\Gamma_i\mapsto4\Gamma_i\) would therefore
multiply each variance by four and each standard deviation by two,
increasing the Gaussian spread.
Our rule instead gives \(c_i=\min\{1,4\}=1\), leaving this
already-small covariance unchanged at the local rescaling step.
The global factor \(\gamma\) is applied afterwards.

CDC-FM uses local covariance in a time-dependent flow-matching path, whereas CMD variants with CDC smoothing use \(\mathcal N(z_i,\Gamma_i^\star)\) as a Gaussian component of its conditional proxy.
The source-derived weights \(w_{qi}\) determine the component probabilities and do not enter the covariance estimation.

\section{Experimental details}
\label{app:experiments}

\subsection{Datasets and representations}
\label{app:datasets-representations}

\textbf{BMMC.}
We use the BMMC CITE-seq data and predefined competition split for RNA-to-protein generation \cite{luecken2021sandbox}.
Inner validation consists of 2,000 randomly drawn cells from the outer-training pool, shared across all methods and training seeds.
Feature selection and the transformations used for training and evaluation are fitted on the remaining inner-training cells.

For cell \(i\) and gene \(g\), RNA counts \(c_{ig}\) are
library-size normalized and log transformed before feature selection:
\[
\widetilde{c}_{ig}
=   
\log\!\left(
1+10^4\frac{c_{ig}}{\sum_{g'}c_{ig'}}
\right).
\]
This follows Seurat's LogNormalize convention \cite{hao2024dictionary}.
The library-size denominator uses the cell's complete input gene panel before masking. 
We remove zero-variance features and retain the 1,000 genes with the largest inner-training empirical variance.

For cell \(i\) and protein \(p\), ADT counts \(a_{ip}\) undergo per-cell, Seurat-style CLR normalization before feature masking:
\[
g_i
=
\exp\!\left(
\frac{1}{P}\sum_{p=1}^{P}\log(1+a_{ip})
\right),
\qquad
\widetilde{a}_{ip}
=
\log(1+a_{ip}/g_i),
\]
where \(P\) is the number of proteins in the full input panel.
Zero-count entries contribute zero to the sum but remain included in \(P\).
This follows the per-cell CLR convention implemented in Seurat v5.3.0\footnote{\url{https://github.com/satijalab/seurat/blob/v5.3.0/R/preprocessing.R}}, rather than subtraction of the mean log count.
Both RNA and ADT normalizations operate on each observation's own counts.
Subsequent feature masks are fitted only on inner training; the ADT mask removes zero-variance proteins.

Separate 50-component PCA transforms with whitening are fitted to the RNA and ADT representations using scikit-learn \cite{pedregosa2011scikit}, using inner-training observations only.
An additional per-coordinate standardizer is fitted to the target PCA coordinates.
All methods use these same source and target representations.
Generator outputs are mapped back to the normalized ADT panel by undoing the additional standardization and applying the inverse target PCA transform.
Because target PCA reduces dimensionality, decoded predictions lie in the retained PCA affine subspace; the inverse map is a reconstruction rather than an exact recovery of the original protein vector. %Note to self: an affine subspace is a linear subspace shifted away from the origin.

For ES, decoded samples and actual held-out normalized ADT observations are mapped by the same per-protein scoring standardizer, fitted on the inner-training normalized ADT panel.
This scoring standardizer is separate from the standardizer applied to target PCA coordinates during training.
Pearson correlation is computed across proteins for each cell, comparing the predictive mean with the observed normalized ADT
vector.
Held-out references are not replaced by their PCA reconstructions.

\textbf{HEST-IDC.}
We use the official four-fold IDC\footnote{\url{https://hest.readthedocs.io/en/latest/tutorials/4-Running-HEST-Benchmark.html}} evaluation protocol \cite{jaume2024hest}, training each neural method once per fold with one fixed training seed shared across methods and folds.
The held-out slides are TENX99 (fold 0), TENX95 (fold 1), NCBI785 (fold 2), and NCBI783 (fold 3).
Within each outer-training fold, a fixed random subset of spots is reserved for validation and shared across methods.
Targets are log-transformed expression values, \(\log(1+\mathrm{count})\), for the official 50-gene panel.
Source representations are histology-patch embeddings extracted using the pretrained UNI2-h encoder \cite{chen2024towards}, whose weights remain frozen throughout our experiments.

For each fold, we fit full-rank PCA whitening to the inner-training gene-expression vectors using scikit-learn \cite{pedregosa2011scikit}, retaining all 50 coordinates.
We then fit a per-coordinate standardizer to the whitened training coordinates.
This follows the same transformation sequence as BMMC, but without target dimensionality reduction.
Both transforms remain frozen during training and are shared across methods.
%Drifting, target-distance bandwidth calibration, and CMD covariance estimation operate in the resulting model space.
We retain the official gene panel without additional gene selection.

Similarly to BMMC, generated samples are decoded by undoing the coordinate standardization and applying the inverse PCA transform.
Because all 50 directions are retained, this mapping is invertible up to numerical precision.
For validation and test ES, decoded samples and observed log-transformed expression vectors are standardized using a separate per-gene scoring standardizer fitted on inner training.
Pearson correlation uses the decoded predictive mean on the official log-transformed expression scale.
Both metrics compare against actual held-out observations, and all methods use the same reporting maps.

\subsection{Training and model selection}
\label{app:training-model-selection}

Generator hyperparameters are fixed in advance or calibrated using inner-training data.
Each neural method has one training trajectory per seed or outer fold.
BMMC uses seeds 42, 43, and 44.
HEST uses seed 42 for each of its four official outer folds.
The circle and sketch studies each use three dataset/training replicates, paired across methods and dimensions, as described in Appendices~\ref{app:synthetic} and~\ref{app:sketch}.

Validation observations are excluded from optimizer batches, the proxy’s reference bank, covariance estimation, and fitted transformations.
Validation queries and sampling seeds are fixed across methods and training seeds within each data partition.
For neural methods, the checkpoint with the lowest validation ES is retained using exponential-moving-average (EMA) weights, with no subsequent training on validation observations.

For BMMC and HEST, we use Adam with an initial learning rate of \(10^{-4}\), zero weight decay, gradient-norm clipping at 1, and EMA decay \(0.999\).
The learning rate follows a cosine schedule without restarts toward \(10^{-6}\), with its horizon equal to the maximum update count.
Validation occurs every 2,000 updates.
% Validation stops after ten consecutive checks without a strictly lower validation ES, and training at the maximum update count or after 72 hours of cumulative wall-clock time, whichever occurs first; on HEST-IDC and in the BMMC runs of CDC-FM, Shortcut, and the Reference Drifting proxy variants, training halts with validation.
Training stops after ten consecutive validation checks without a strictly lower validation ES, at the maximum update count, or after 72 hours of cumulative wall-clock time, whichever occurs first.

\begin{table}[t]
\centering
\footnotesize
\setlength{\tabcolsep}{4pt}
\renewcommand{\arraystretch}{1.15}
\begin{tabularx}{\linewidth}{
@{}l*{4}{>{\centering\arraybackslash}X}@{}
}
\toprule
Setting & BMMC & HEST-IDC & Circle & Sketch \\
\midrule
Replicates & 3 seeds & 4 folds & 3 datasets/seeds & 3 datasets/seeds \\
Training pairs & -- & -- & 512 & 5,000 \\
Query batch size & 128 & 64 & 32 & 32 \\
Generated particles \(R\) & 64 & 64 & 16 & 32 \\
Positive budget \(S\) & 64 & 64 & 16 & 32 \\
Validation queries & 512 & All validation spots & 512 & 512 \\
Samples per validation query & 64 & 64 & 64 & 64 \\
Samples per test query & 64 & 64 & 128 & 128 \\
Validation interval (updates) & 2,000 & 2,000 & 500 & 500 \\
Patience (checks) & 10 & 10 & 10 & 10 \\
Maximum updates & 200,000 & 200,000 & 20,000 & 200,000 \\
Wall-clock limit per run & 72 h & 72 h & 48 h (campaign) & 24 h \\
\bottomrule
\end{tabularx}
\caption{Training and sampling settings.
The \(R\) and \(S\) budgets apply to drifting;
realized positive counts depend on the variant.
Maximum updates also define the cosine-schedule horizon.
The wall-clock limit is an additional stopping criterion; for the circle it bounds the sequential campaign rather than a single run.
All neural methods are evaluated using their best validation-selected
EMA checkpoint.}
\label{tab:training_configuration}
\end{table}

BMMC uses an MLP with hidden width 256 and four layers, with a 32-dimensional time embedding where required.
The drifting generator takes eight-dimensional Gaussian noise. HEST uses a gene-token DiT with width 256, six blocks, eight attention heads, and MLP ratio 4.
The HEST drifting generator takes 50-dimensional Gaussian noise.
Within each dataset, backbone widths and depths are held fixed across methods, with input, output, and time-conditioning components adapted to each method.

\paragraph{Proxy and field calibration.} Proxy breadth is selected before generator training from \(\{4,8,16,32,64,128\}\), using the inner-validation procedure in Appendix~\ref{app:source-neighborhood-calibration}.
The selected breadth and training support are \((M,L)=(64,512)\) for BMMC and \((32,256)\) for every HEST fold.
Their inner-validation splits use seed 20240701.

For KGD-based runs, after selecting \(M\), we calibrate a shared bandwidth \(h\) by sampling 64 pairs of training targets from each calibration query's proxy, sampling without replacement within each pair but allowing reference entries to recur across pairs.
We take the median pairwise target distance within each query, then the median across calibration queries, with a floor of \(10^{-6}\).
Distances are measured in the drifting space before CDC perturbation.
The resulting bandwidth \(h\) is fixed during training.
For each KGD-based run, let \(v_0\) be the median initial field norm on its calibration batch.
We set
\[
\eta=\frac{0.1h}{v_0}
\]
and keep it fixed throughout optimization.
This makes the median initial displacement equal to \(10\%\) of the kernel bandwidth, providing a conservative update relative to the distance scale over which the kernel varies.

The positive budget \(S\) is not necessarily the realized number of positives.
For BMMC, A and B use the single observed paired target, and C uses one fresh CDC perturbation of that target per iteration.
D and E draw \(S\) proxy positives per query, with E applying CDC perturbations.
More generally, A--C select at most \(S\) eligible observations without replacement, while D/E draw \(S\) proxy samples with replacement. %by this i mean: if there were more than one target example for the same source representation, i would select it, but no, there's only one
The Reference Drifting variants with the discrete and CDC-smoothed proxies use the same proxy weights, positive sampling, and, where applicable, CDC geometry as D and E, respectively.

\paragraph{Method-specific settings.}
The fixed settings are summarized in Table~\ref{tab:fixed_method_settings}.
For CDC covariance estimation, as detailed in Appendix~\ref{app:cdc-covariance}, we construct a separate neighborhood in target space, distinct from the source-space neighborhood used to define the CMD proxy.
Each covariance neighborhood contains the target itself and its 255 nearest training targets with representations different from the center.
The distance to the eighth nearest such target sets the local Gaussian weighting scale.
We adopt \(k_{\mathrm{cdc}}=256\) and \(k_{\mathrm{bw}}=8\), values used in the single-cell and image experiments of \citet[Appendix~G]{bamberger2026carre}, and hold them fixed across our real-data experiments.
C/E retain the full supported covariance rank.
CDC-FM retains its own estimator and numerical thresholding, as distinguished in Appendix~\ref{app:cdc-covariance}.

\begin{table}[t]
\centering
\small
\setlength{\tabcolsep}{5pt}
\begin{tabularx}{\linewidth}{@{}lX@{}}
\toprule
Method & Setting \\
\midrule
Reference Drifting variants &
Temperatures \(\{0.02,0.05,0.20\}\);
unit multiplier on the sum of normalized fields \\

KGD variants B--E &
Fixed calibrated \(h\) and \(\eta=0.1h/v_0\) \\

CDC-based methods &
\(\gamma_{\mathrm{cdc}}=0.5\);
maximum supported rank, subject to each estimator's
numerical rules \\

MeanFlow / iMeanFlow &
\(p_{\mathrm{interval}}=0.25\) / \(0.5\) \\

Shortcut & 128-level training discretization. One quarter of each batch uses self-consistency targets and three quarters use empirical flow-matching targets. \\

iCT &
\(p_{\mathrm{mean}}=-1.1\), \(p_{\mathrm{std}}=2\),
\(\sigma_{\min}=0.002\), \(\sigma_{\max}=80\),
\(\sigma_{\mathrm{data}}=0.5\), \(\rho=7\),
\(s_0=10\), \(s_1=1280\) \\
\bottomrule
\end{tabularx}
\caption{Fixed method-specific settings.
Shortcut's training discretization is distinct from
its inference evaluation count.}
\label{tab:fixed_method_settings}
\end{table}

The fixed settings combine published configurations with explicit study-level choices.
Reference Drifting uses the published temperature set and field normalization \cite[Appendix~A.6]{deng2026generative}.
For MeanFlow and iMeanFlow, \(p_{\mathrm{interval}}\) is the probability of sampling a nonzero time interval.
The values \(0.25\) and \(0.5\) follow their respective experimental settings \cite{geng2026mean,geng2026improved}.
The iCT noise-sampling parameters and discretization curriculum follow \citet{song2024improved}.

Shortcut retains the published 128-step base discretization \cite{frans2025one}.
Consistent with the original paper, we use a bootstrap fraction of \(0.25\), assigning one quarter of each batch to the self-consistency objective and three quarters to the empirical flow-matching objective.
The inference evaluation count is specified separately.

For covariance-based methods, retaining the maximum supported rank avoids introducing a separately tuned rank parameter.
The common numerical setting \(\gamma_{\mathrm{cdc}}=0.5\) does not imply identical perturbation magnitudes under the
different covariance estimators.
The KGD bandwidth and drift multiplier follow our training-data calibration rules described above.

Reference Drifting normalizes the field separately at each temperature and sums the normalized fields \cite[Appendix~A.6]{deng2026generative}.
Our implementation evaluates affinities in linear-space float64.
Under the HEST configuration (\(R=64\), 50 target coordinates), the two smaller temperatures underflow near initialization, so early training is driven by the largest temperature only.

The synthetic experiments use 512 validation pairs and 256 test conditions per replicate, with 512 training pairs for the circle task at ambient dimensions \(D\in\{2,64,128,256,512\}\) and 5,000 for the sketch task at \(D\in\{2,8,64,256\}\).
The circle MLPs have hidden width 128 and three layers; the sketch MLPs have hidden width 512 and six layers, chosen on a pilot in which the circle-sized network was capacity-limited; both use a 32-dimensional time embedding where required.
Generator noise has dimension \(D\) for every method, without supplying the models with the underlying two-dimensional structure.
They use the same Adam, learning-rate endpoints, weight decay, gradient clipping, and EMA settings as the real-data experiments, with the schedules in Table~\ref{tab:training_configuration}.
Validation uses the single saved target at each condition.
Oracle samples are reserved for final evaluation as described in Appendices~\ref{app:synthetic} and~\ref{app:sketch}.

\subsection{Evaluation}
\label{app:evaluation}

Real-data test queries provide one observed target. 
ES can be evaluated against this observation, and averaging over held-out queries estimates expected conditional predictive performance \cite{gneiting2007strictly}.
In contrast, Wasserstein-1 distance to the observed point mass reduces to the expected distance from a predictive draw to that observation, rather than distance to the unobserved conditional distribution.
Both synthetic tasks supply independent oracle targets at each condition, allowing us to compare single-observation ES with oracle-averaged ES and empirical conditional Wasserstein-1.
This assesses whether conclusions drawn from single-observation ES agree with those obtained when the conditional distribution can be sampled directly (Appendices~\ref{app:synthetic} and~\ref{app:sketch}).

For query \(q\), draw \(K\geq2\) independent predictive samples \(\widehat y_{q1},\ldots,\widehat y_{qK}\).
Let \(\psi\) be the fixed reporting map and \(y_q\) the observed held-out target.
We estimate ES as
\begin{equation}
\label{eq:energy_score}
\widehat{\mathrm{ES}}_q
=
\frac1K\sum_{k=1}^K
\|\psi(\widehat y_{qk})-\psi(y_q)\|_2
-
\frac1{2K(K-1)}
\sum_{k\ne\ell}
\|\psi(\widehat y_{qk})-\psi(\widehat y_{q\ell})\|_2.
\end{equation}
The second sum runs over ordered distinct pairs, yielding an unbiased Monte Carlo estimator. 
ES is strictly proper for distributions in the reporting space with finite expected Euclidean norm \cite{gneiting2007strictly}.
The reporting maps and sample budgets are specified in Appendix~\ref{app:datasets-representations}, Table~\ref{tab:training_configuration}, and the task-specific synthetic appendices.

\paragraph{Aggregation.}
For BMMC, query-level scores are averaged within each donor, then equally across donors.
For HEST, ES is averaged over held-out spots within each fold, and the four folds receive equal weight.
Circle scores are averaged over test conditions within each replicate.
Sketch test conditions draw their stroke uniformly, rather than in proportion to stroke length as in training, and their per-query scores are likewise averaged within each replicate.
All methods share the final reporting map, sample budget, and aggregation rule within each dataset.

We report means and sample standard deviations across three training seeds for BMMC generators or three sampling seeds for its direct proxies, four outer folds for HEST, and three dataset/training replicates for the synthetic experiments.
These standard deviations describe the corresponding
sources of variation and are not confidence intervals.

\paragraph{Predictive-mean correlation.}
Pearson correlation complements ES on the biological tasks by assessing the decoded predictive mean.
For BMMC, correlation is computed across proteins within each cell, followed by donor-balanced averaging.
For HEST, correlation is computed across held-out spots separately for each gene, then averaged over the 50 genes within each fold, following the benchmark protocol \cite{jaume2024hest}.
These correlations assess point predictions and do not measure the predicted uncertainty.

\subsection{Computational cost}
\label{app:cost}

\paragraph{Training metric.}
% All training costs reduce to one common metric: mean wall-clock time per optimizer update, that is, end-to-end training wall time divided by the number of updates performed.
For BMMC, circle, and sketch, training cost is the recorded training-loop wall time divided by the number of optimizer updates actually performed, averaged over the reported runs.
Everything inside the training loop counts, including data batching, positive retrieval, the loss and its backward pass, EMA updates, periodic validation and checkpointing. 
The BMMC totals in Section~\ref{sec:cost} are mean recorded training-loop durations.

For HEST-IDC, we benchmark all methods on fold 3 with seed 42, using one A100-80GB GPU.
After 50 unmeasured warm-up updates, we time 2,000 updates, one full inner-validation pass, and one checkpoint write, synchronizing the GPU at measurement boundaries.
We retain the reported training settings and the 200,000-update learning-rate horizon.
Preparation is excluded.
These fixed-window measurements are not extrapolated to total training durations.
For A--E, the BMMC and synthetic timings include a second field evaluation for diagnostics, whereas HEST evaluates the field once per update.
% Synthetic CPU timings were collected across sessions and are sensitive to shared-node load.

\begin{table}[h]
\centering
\caption{
% Mean wall-clock time per optimizer update (ms), averaged over replicates.
Mean wall-clock time per optimizer update (ms), averaged over reported replicates for circle, sketch, and BMMC.
Circle: 2-D, 512 training pairs, CPU, $\le$20k updates with patience, 3 replicates.
Sketch: 2-D, 5,000 training pairs, CPU, $\le$200k updates with patience, 3 replicates (CDC-FM: one; Reference Drifting: two).
Sketch A averages two replicates, as the third reached the 24-hour wall and has no recorded training time.
Sketch CDC-FM reports its single unloaded-node replicate: the other two ran on a heavily loaded node, 7.6$\times$ slower for the identical workload, and are excluded.
BMMC (RNA$\to$ADT): up to 200k updates with patience, 3 seeds, one A100 per run.
HEST-IDC: fixed-window benchmark on fold 3, one A100-80GB.
Dashes: variant not run in that configuration.}
\label{tab:per_update}
\begin{tabular}{lrrrr}
\toprule
 & Circle & Sketch & BMMC & HEST-IDC \\
\midrule
Reference Drifting (A)          & 7.1  & 141 & 13.3 & 465.88 \\
Ref. Drifting + proxy   & --   & --  & 15.3 & 469.44 \\
Ref. Drifting + proxy + CDC   & --   & --  & 21.2 & 472.24 \\
KGD (B)               & 4.9  & 153 & 7.7 & 462.62 \\
KGD + CDC (C)           & 5.4  & --  & 8.0 & --  \\
KGD + proxy (D)         & 5.6  & --  & 8.6 & 465.97  \\
KGD + proxy + CDC (E)     & 12.0 & 162 & 13.6 & 469.07 \\
\midrule
FM                    & 8.2  & 213 & 3.4 & 483.41 \\
CDC-FM                & --   & 149 & 107.3 & 535.59 \\
MeanFlow              & 4.0  & 29  & 7.9 & 55.16  \\
iMeanFlow             & 4.2  & 29  & 8.3 & 60.32  \\
Shortcut              & 4.4  & 23.5  & 5.9 & 35.95  \\
iCT                   & 2.5  & 25  & 4.9 & 30.24  \\
\bottomrule
\end{tabular}
\end{table}

\paragraph{Inference metric.}
% Sampling cost is wall-clock time per generated sample, each method using its own sampler at the stated NFE.
% Circle and sketch times are recorded during the final evaluation (CPU, 3 replicates each).
Sampling cost is wall-clock time for the fixed evaluation set of \(256\times128\) samples, each method using its own sampler at the stated NFE.
Circle and sketch times are recorded during final evaluation on CPU, with replicate counts specified in Table~\ref{tab:inference}.
CPU timings vary with node load.
% CPU timings vary with node load: one circle replicate of D and E ran on a slower node (6.5 and 15.0\,ms per update against 5.1 and 10.6 for the other two; 0.113 and 0.117\,s per evaluation against 0.058--0.067), and sketch replicates of one method differ by up to 70\%, so per-evaluation times differ by less between methods than between replicates of the same method, and only ratios measured within one run are quoted in the text.
Measured times track the nominal NFE counts: 50 steps cost \(46.4\times\) (circle) and \(49.9\times\) (sketch) a single step of the same flow model.

\begin{table}[h]
\centering
\caption{Sampling cost. Seconds for the full evaluation set of 256 test conditions
$\times$ 128 samples (CPU, $D{=}2$, 3-replicate mean).
Sketch CDC-FM averages two replicates.
Dashes: variant not run in that configuration.}
\label{tab:inference}
\begin{tabular}{lrrr}
\toprule
 & NFE & Circle (s) & Sketch (s) \\
\midrule
Reference Drifting (A)   & 1  & 0.062 & 1.500 \\
KGD (B)        & 1  & 0.070 & 1.806 \\
KGD + CDC (C)    & 1  & 0.060 & --    \\
KGD + proxy (D)  & 1  & 0.079 & --    \\
KGD + proxy + CDC (E)        & 1  & 0.081 & 1.615 \\
\midrule
FM             & 1  & 0.063 & 1.998 \\
FM             & 20 & 1.174 & 39.98 \\
FM             & 50 & 2.923 & 99.72 \\
CDC-FM         & 1  & --    & 1.301 \\
CDC-FM         & 20 & --    & 25.92 \\
CDC-FM         & 50 & --    & 64.86 \\
MeanFlow       & 1  & 0.061 & 1.828 \\
iMeanFlow      & 1  & 0.062 & 1.487 \\
Shortcut       & 1  & 0.062 & 1.752 \\
iCT            & 1  & 0.064 & 1.993 \\
\bottomrule
\end{tabular}
\end{table}

Measured times track the nominal NFE counts: 50 steps cost \(46.4\times\) (circle) and \(49.9\times\) (sketch) a single step of the same flow model.

\subsection{Supplementary BMMC results}
\label{app:bmmc}

Table~\ref{tab:bmmc_supplement} reports individual-seed results and the complete FM and CDC-FM inference-budget sweep.
% All scores use the retained EMA checkpoints and the donor-balanced evaluation defined in Appendix~\ref{app:evaluation}.
Neural generators use their retained EMA checkpoints, and all scores follow the donor-balanced evaluation defined in Appendix~\ref{app:evaluation}.
For each flow model and seed, the same checkpoint is evaluated at 1, 20, and 50 NFE.

KGD with the proxy and CDC (E) achieves the lowest ES for every seed.
The proxy lowers ES both with and without CDC in every seed.
CDC also lowers ES both with and without the proxy in every seed.
Increasing the flow budget from 1 to 20 NFE improves ES by 14.80\% for FM and 4.66\% for CDC-FM, with much smaller additional gains from 20 to 50 NFE: 0.64\% and 0.10\% respectively.
Neither flow model reaches variant E at any evaluated budget.
KGD-CDC has the highest mean Pearson correlation when all ablation variants are included, illustrating the difference between distributional and predictive-mean rankings.

% Validation stopped by patience after 22,000--198,000 updates in all 33 runs, except for CDC-FM, optimization then continued to the 200,000-update horizon, which does not change the selected checkpoint.
Stopping follows the method-specific rules described in Appendix~\ref{app:training-model-selection}.
The three training-seed results share the same data partition, so their standard deviation measures training-run variation rather than variation across test populations.

\begin{table}[t]
\centering
\footnotesize
\setlength{\tabcolsep}{3pt}
\begin{tabular*}{\linewidth}{@{\extracolsep{\fill}}lcrrrr@{}}
\toprule
\multicolumn{6}{c}{(a) Energy Score $\downarrow$} \\
\midrule
Method & NFE & Seed 42 & Seed 43 & Seed 44 & Mean $\pm$ SD \\
\midrule
FM & 1 & $8.223$ & $8.289$ & $8.173$ & $8.228\pm0.058$ \\
FM & 20 & $7.010$ & $7.054$ & $6.966$ & $7.010\pm0.044$ \\
FM & 50 & $6.965$ & $7.008$ & $6.922$ & $6.965\pm0.043$ \\
CDC-FM & 1 & $7.074$ & $7.121$ & $7.657$ & $7.284\pm0.324$ \\
CDC-FM & 20 & $7.001$ & $7.019$ & $6.814$ & $6.945\pm0.113$ \\
CDC-FM & 50 & $7.001$ & $7.019$ & $6.796$ & $6.938\pm0.124$ \\
MeanFlow & 1 & $7.220$ & $7.173$ & $7.123$ & $7.172\pm0.049$ \\
iMeanFlow & 1 & $7.162$ & $7.134$ & $7.086$ & $7.128\pm0.038$ \\
Shortcut & 1 & $6.982$ & $6.893$ & $7.139$ & $7.004 \pm 0.124$ \\
iCT & 1 & $6.980$ & $7.012$ & $7.057$ & $7.017\pm0.038$ \\
Direct proxy & -- & $6.711$ & $6.713$ & $6.714$ & $6.712 \pm 0.001$ \\
Direct proxy + CDC & -- & $6.617$ & $6.617$ & $6.617$ & $6.617 \pm 0.000$ \\
Reference Drifting (A) & 1 & $8.336$ & $8.287$ & $8.277$ & $8.300\pm0.031$ \\
Ref. Drifting + proxy & 1 & $6.657$ & $6.664$ & $6.662$ & $6.661 \pm 0.004$ \\
Ref. Drifting + proxy + CDC & 1 & $6.597$ & $6.587$ & $6.583$ & $6.589 \pm 0.007$ \\
KGD (B) & 1 & $6.868$ & $6.862$ & $6.834$ & $6.855\pm0.018$ \\
KGD + CDC (C) & 1 & $6.772$ & $6.821$ & $6.774$ & $6.789\pm0.028$ \\
KGD-proxy (D) & 1 & $6.612$ & $6.620$ & $6.603$ & $6.611 \pm 0.009$ \\
KGD + proxy + CDC (E) & 1 & $\mathbf{6.543}$ & $\mathbf{6.557}$ & $\mathbf{6.540}$ & $\mathbf{6.547\pm0.009}$ \\
\addlinespace[4pt]
\midrule
\multicolumn{6}{c}{(b) Pearson $\uparrow$} \\
\midrule
Method & NFE & Seed 42 & Seed 43 & Seed 44 & Mean $\pm$ SD \\
\midrule
FM & 1 & $0.880$ & $0.879$ & $0.881$ & $0.880\pm0.001$ \\
FM & 20 & $0.882$ & $0.881$ & $0.882$ & $0.881\pm0.000$ \\
FM & 50 & $0.882$ & $0.881$ & $0.882$ & $0.882\pm0.000$ \\
CDC-FM & 1 & $0.859$ & $0.853$ & $0.882$ & $0.864\pm0.015$ \\
CDC-FM & 20 & $0.866$ & $0.863$ & $0.882$ & $0.870\pm0.010$ \\
CDC-FM & 50 & $0.866$ & $0.863$ & $0.882$ & $0.870\pm0.010$ \\
MeanFlow & 1 & $0.874$ & $0.875$ & $0.877$ & $0.876\pm0.002$ \\
iMeanFlow & 1 & $0.877$ & $0.878$ & $0.879$ & $0.878\pm0.001$ \\
Shortcut & 1 & $0.878$ & $0.875$ & $0.875$ & $0.876 \pm 0.002$ \\
iCT & 1 & $\mathbf{0.883}$ & $0.881$ & $0.880$ & $0.881\pm0.002$ \\
Direct proxy & -- & $0.876$ & $0.876$ & $0.876$ & $0.876 \pm 0.000$ \\
Direct proxy + CDC & -- & $0.876$ & $0.876$ & $0.876$ & $0.876 \pm 0.000$ \\
Reference Drifting (A) & 1 & $0.872$ & $0.870$ & $0.872$ & $0.871\pm0.001$ \\
Ref. Drifting + proxy & 1 & $0.878$ & $0.877$ & $0.878$ & $0.878 \pm 0.000$ \\
Ref. Drifting + proxy + CDC & 1 & $0.877$ & $0.877$ & $0.878$ & $0.877 \pm 0.000$ \\
KGD (B) & 1 & $0.881$ & $0.882$ & $0.882$ & $0.882\pm0.000$ \\
KGD + CDC (C) & 1 & $0.880$ & $\mathbf{0.883}$ & $\mathbf{0.883}$ & $\mathbf{0.882\pm0.001}$ \\
KGD + proxy (D) & 1 & $0.877$ & $0.877$ & $0.877$ & $0.877\pm0.000$ \\
KGD + proxy + CDC (E) & 1 & $0.877$ & $0.877$ & $0.877$ & $0.877\pm0.000$ \\
\bottomrule
\end{tabular*}
\caption{Complete BMMC RNA-to-protein results. Each seed column reports a test summary for the same 15,066 cells, using 64 predictive samples per cell. The final column gives the mean and sample standard deviation across seeds. Bold marks the best mean or individual-seed value within each panel, using values before rounding and without a significance claim. FM and CDC-FM inference budgets reuse the same trained checkpoints. For direct proxies, variability across seeds reflects Monte Carlo sampling rather than generator training.}
\label{tab:bmmc_supplement}
\end{table}

\subsection{Supplementary HEST-IDC results}
\label{app:hest}

Table~\ref{tab:hest_supplement} reports results for each held-out slide, with one training run per neural method and outer fold.
Reference Drifting with the proxy and CDC has the lowest ES on TENX95, NCBI785, and NCBI783, while CDC-FM at 50 NFE is best on TENX99.
% The Pearson winners vary across slides: MeanFlow on TENX99, Shortcut on TENX95, CMD on NCBI785, and iMeanFlow on NCBI783.
The Pearson winners vary across slides: Shortcut on TENX99, iCT on TENX95, the direct proxy on NCBI785, and iMeanFlow on NCBI783.
MeanFlow has the highest Pearson correlation averaged across folds.
The reported standard deviations describe variation across these four outer folds, not repeated training seeds within a fold.

Table~\ref{tab:hest_flow_budgets} gives the complete flow inference-budget sweep using the same retained checkpoints.
Both flow models improve mean ES as NFE increases, but remain above the evaluated CMD variants at 50 NFE.
Pearson does not improve monotonically with the inference budget.

All 48 neural training runs stop by patience after 22,000--88,000 updates.
% CMD runs for 48,000, 82,000, 44,000, and 82,000 updates in folds 0--3, respectively, compared with 22,000--30,000 for the other methods.
Variant E runs for 62,000, 88,000, 62,000, and 82,000 updates in folds 0--3, respectively, compared with 22,000--64,000 for the other neural methods.
Every run stops 20,000 updates after its retained checkpoint, consistent with ten unsuccessful validation checks at 2,000-update intervals.

\begin{table}[t]
\centering
\footnotesize
\setlength{\tabcolsep}{3pt}
\begin{tabular*}{\linewidth}{@{\extracolsep{\fill}}lcrrrrr@{}}
\toprule
\multicolumn{7}{c}{(a) Energy Score $\downarrow$} \\
\midrule
Method & NFE & TENX99 & TENX95 & NCBI785 & NCBI783 & Mean $\pm$ SD \\
\midrule
FM & 50 & $5.416$ & $8.157$ & $7.833$ & $5.666$ & $6.768\pm1.427$ \\
CDC-FM & 50 & $\mathbf{5.058}$ & $8.136$ & $7.383$ & $5.535$ & $6.528\pm1.468$ \\
MeanFlow & 1 & $5.728$ & $9.251$ & $7.572$ & $5.929$ & $7.120\pm1.643$ \\
iMeanFlow & 1 & $5.672$ & $9.040$ & $7.378$ & $5.734$ & $6.956\pm1.598$ \\
Shortcut & 1 & $6.099$ & $8.817$ & $7.386$ & $5.963$ & $7.066 \pm 1.332$ \\
iCT & 1 & $5.377$ & $8.339$ & $7.928$ & $5.482$ & $6.781\pm1.571$ \\
Direct proxy & -- & $5.795$ & $8.289$ & $6.683$ & $5.451$ & $6.555 \pm 1.268$ \\
Direct proxy + CDC & -- & $5.600$ & $8.019$ & $6.513$ & $5.322$ & $6.363 \pm 1.216$ \\
Reference Drifting (A) & 1 & $6.000$ & $8.157$ & $7.351$ & $5.970$ & $6.870\pm1.073$ \\
Ref. Drifting + proxy & 1 & $5.745$ & $8.103$ & $6.540$ & $5.216$ & $6.401 \pm 1.258$ \\
Ref. Drifting + proxy + CDC & 1 & $5.575$ & $\mathbf{7.744}$ & $\mathbf{6.367}$ & $\mathbf{5.171}$ & $\mathbf{6.214 \pm 1.134}$ \\
KGD (B) & 1 & $5.656$ & $7.955$ & $7.359$ & $5.511$ & $6.620\pm1.223$ \\
KGD + proxy (D) & 1 & $5.617$ & $7.918$ & $6.429$ & $5.269$ & $6.308 \pm 1.178$ \\
KGD + proxy + CDC (E) & 1 & $5.494$ & $7.762$ & $6.568$ & $5.219$ & $6.261 \pm 1.158$ \\
\addlinespace[4pt]
\midrule
\multicolumn{7}{c}{(b) Pearson $\uparrow$} \\
\midrule
Method & NFE & TENX99 & TENX95 & NCBI785 & NCBI783 & Mean $\pm$ SD \\
\midrule
FM & 50 & $0.414$ & $0.563$ & $0.502$ & $0.647$ & $0.532\pm0.099$ \\
CDC-FM & 50 & $0.423$ & $0.530$ & $0.473$ & $0.619$ & $0.512\pm0.084$ \\
MeanFlow & 1 & $0.442$ & $0.572$ & $0.509$ & $0.660$ & $\mathbf{0.546\pm0.093}$ \\
iMeanFlow & 1 & $0.440$ & $0.571$ & $0.504$ & $\mathbf{0.663}$ & $0.544\pm0.095$ \\
Shortcut & 1 & $\mathbf{0.446}$ & $0.556$ & $0.498$ & $0.642$ & $0.536 \pm 0.084$ \\
iCT & 1 & $0.423$ & $\mathbf{0.574}$ & $0.496$ & $0.654$ & $0.537\pm0.100$ \\
Direct proxy & -- & $0.387$ & $0.535$ & $\mathbf{0.532}$ & $0.621$ & $0.519 \pm 0.097$ \\
Direct proxy + CDC & -- & $0.383$ & $0.533$ & $0.530$ & $0.619$ & $0.516 \pm 0.098$ \\
Reference Drifting (A) & 1 & $0.387$ & $0.548$ & $0.489$ & $0.607$ & $0.508\pm0.094$ \\
Ref. Drifting + proxy & 1 & $0.402$ & $0.535$ & $0.525$ & $0.649$ & $0.528 \pm 0.101$ \\
Ref. Drifting + proxy + CDC & 1 & $0.395$ & $0.537$ & $0.522$ & $0.645$ & $0.525 \pm 0.102$ \\
KGD (B) & 1 & $0.371$ & $0.537$ & $0.498$ & $0.619$ & $0.506\pm0.103$ \\
KGD + proxy (D) & 1 & $0.410$ & $0.531$ & $0.513$ & $0.625$ & $0.520 \pm 0.088$ \\
KGD + proxy + CDC (E) & 1 & $0.392$ & $0.526$ & $0.499$ & $0.624$ & $0.510 \pm 0.095$ \\
\bottomrule
\end{tabular*}
\caption{HEST-IDC results by held-out slide. Columns correspond to folds 0--3, respectively. The final column gives the equal-weight mean and sample standard deviation across folds. Bold identifies the best value before rounding within each panel, without a significance claim. FM and CDC-FM use 50 NFE here. Every score uses 64 predictive samples per spot. Neural generators use their best validation-selected EMA checkpoint.}
\label{tab:hest_supplement}
\end{table}

\begin{table}[t]
\centering
\footnotesize
\setlength{\tabcolsep}{6pt}
\begin{tabular}{@{}lcrr@{}}
\toprule
Method & NFE & ES $\downarrow$ & Mean Pearson $\uparrow$ \\
\midrule
FM & 1 & $7.886\pm1.679$ & $0.531$ \\
FM & 20 & $6.821\pm1.439$ & $0.532$ \\
FM & 50 & $6.768\pm1.427$ & $0.532$ \\
CDC-FM & 1 & $7.062\pm1.492$ & $0.516$ \\
CDC-FM & 20 & $6.548\pm1.475$ & $0.512$ \\
CDC-FM & 50 & $6.528\pm1.468$ & $0.512$ \\
\bottomrule
\end{tabular}
\caption{HEST-IDC flow inference-budget sweep. ES is reported as mean $\pm$ sample standard deviation across four folds. Pearson is the mean across the same folds. All budgets reuse each fold's retained checkpoint.}
\label{tab:hest_flow_budgets}
\end{table}

\subsection{Synthetic conditional-circle experiment}
\label{app:synthetic}

\begin{figure}[h]
  \centering
  \includegraphics[width=\textwidth]{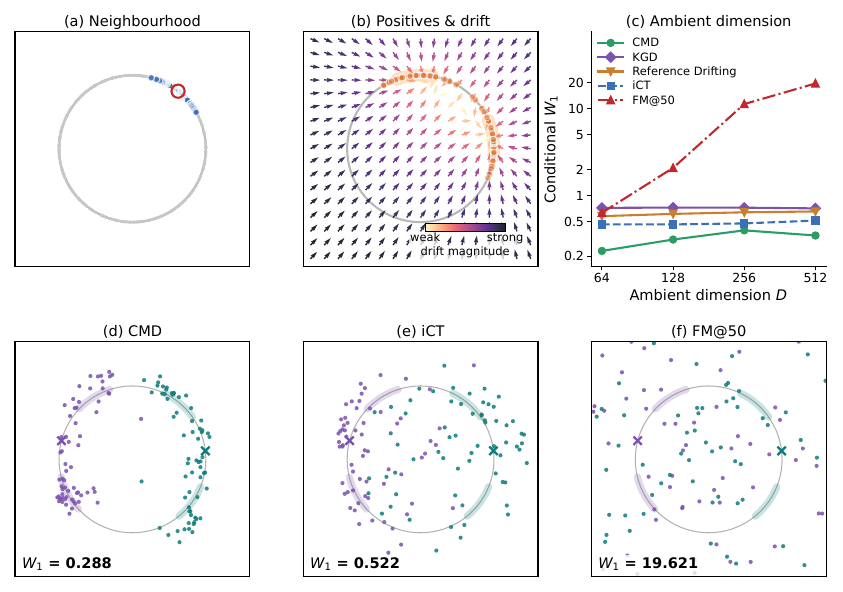}
  % \caption{Two-arc circle transport: a point at angle $t$ on the source circle is paired
  % with a point at angle $t \pm u$ on the target circle, $u \sim \mathcal{U}[0.5, 1]$ rad,
  % so every conditional is two arcs.
  % \textbf{(a)}~A query (ring) and its $M{=}64$ retrieved training sources (blue).
  % \textbf{(b)}~Their targets, the proxy positives (orange), cover the query's two-arc
  % conditional (shaded); arrows show the drift direction they induce, coloured by magnitude.
  % \textbf{(c)}~Conditional $W_1$ as the planar task is embedded isometrically in $D$
  % dimensions (mean of three seeds; solid: drifting methods).
  % \textbf{(d)--(f)}~Test samples for two conditions ($\times$) at $D{=}512$ (one seed),
  % projected to the plane, with the true support shaded. FM@50 uses 50 steps; all others one.}
\caption{Two-arc circle transport: a point at angle $t$ on the source circle is paired
with a point at angle $t \pm u$ on the target circle, $u \sim \mathcal{U}[0.5, 1]$ rad,
so every conditional is two arcs.
\textbf{(a)}~A query marked by a red circle and its 64 nearest eligible training
sources (blue). The full proxy uses $L_q{=}511$ candidates with effective
neighborhood size $M{=}64$.
\textbf{(b)}~Their paired targets (orange) cover the query's two-arc conditional
(shaded). Arrows show weighted kernel attraction toward these displayed targets,
coloured by magnitude.
\textbf{(c)}~Conditional $W_1$ as the planar task is embedded isometrically in $D$
dimensions (mean of three seeds, solid lines denote drifting methods).
\textbf{(d)--(f)}~Test samples for two conditions ($\times$) at $D{=}512$ (one seed),
projected to the plane, with the true support shaded. FM@50 uses 50 steps.
All other displayed methods use one.}
  \label{fig:mechanism}
\end{figure}

\paragraph{Ambient-dimensionality sweep.}
We embed the same two-dimensional source and target vectors using
independently sampled random matrices with orthonormal columns,
held fixed throughout training and evaluation:
\(x_D=A_Dx\) and \(y_D=B_Dy\), with
\(A_D^\top A_D=B_D^\top B_D=I_2\), for
\(D\in\{64,128,256,512\}\).
The maps preserve Euclidean distances between embedded observations
and do not change the intrinsic conditional problem.
The generator operates in the ambient coordinates, receives
\(D\)-dimensional noise, and is not given either embedding matrix.
We retain 512 training pairs and the same hidden width of 128 across
dimensions. Input/output dimensions, and therefore total parameter
counts, change with \(D\).
Evaluation uses the full ambient coordinates, so errors outside
the embedded target plane are not removed by projection.

The conditional \(W_1\) and both ES summaries are reported in
Tables~\ref{tab:synthetic_dim_w1}--\ref{tab:synthetic_dim_es_oracle}.
D/E are the leading pair at every dimension under all three metrics,
although their relative ordering varies.
For example, at \(D=128\), D has lower mean \(W_1\) and
oracle-averaged ES, while E has slightly lower single-observation ES.
The agreement therefore concerns the main method comparisons,
not identical rankings for every small difference.
This is an empirical comparison of estimators; propriety of ES
follows from its theoretical definition, not from agreement on
this experiment.

Independent oracle-versus-oracle sampling gives
\(W_1=0.083\pm0.002\) at every dimension.
Direct sampling from the frozen proxy gives approximately
\(0.156\pm0.013\), or \(0.154\pm0.014\) after CDC smoothing,
also essentially unchanged with dimension.
These are finite-sample reference scores, not lower bounds that
every estimated model score must exceed.
Their stability separates the unchanged proxy approximation from
the dimension-dependent difficulty of fitting a generator.
The selected breadths are \(64,64,32\) for replicates
42, 43, and 44, respectively, at each of the four dimensions.

\paragraph{Training limits.}
All methods complete three replicates at \(D\in\{64,128,256\}\).
CDC-FM follows the published update, which eigendecomposes a \(D\times D\) local covariance for every training example; its per-update cost grows by \(2.3\times\) and \(4.0\times\) across the two doublings from \(D=64\) to \(D=256\), and its three \(D=512\) runs, could not complete within the campaign's 48-hour allocation and were stopped, so that entry is marked n.c.
Where it completes, CDC-FM reproduces FM to three decimals at every dimension and budget: under the published capping rule, the 512 training targets on the unit circle give a covariance cap of order \(10^{-6}\), so the perturbation is numerically inert on this task.
FM and CDC-FM reach the 20,000-update limit at every dimension, as do all D/E runs at \(D=512\).
The results therefore describe performance under the stated architecture and training budget, not converged population optima.

\begin{table}[t]
\centering
\footnotesize
\setlength{\tabcolsep}{3pt}
\begin{tabular*}{\linewidth}{@{\extracolsep{\fill}}lcrrrr@{}}
\toprule
Method & NFE & $D=64$ & $D=128$ & $D=256$ & $D=512$ \\
\midrule
Reference Drifting (A) & 1 & $0.579\pm0.004$ & $0.615\pm0.007$ & $0.641\pm0.017$ & $0.656\pm0.014$ \\
KGD (B) & 1 & $0.721\pm0.002$ & $0.727\pm0.002$ & $0.725\pm0.006$ & $0.712\pm0.009$ \\
KGD-CDC (C) & 1 & $0.721\pm0.003$ & $0.728\pm0.002$ & $0.726\pm0.004$ & $0.714\pm0.014$ \\
KGD-proxy (D) & 1 & $0.319\pm0.197$ & $\mathbf{0.297\pm0.084}$ & $\mathbf{0.358\pm0.177}$ & $0.350\pm0.042$ \\
KGD + proxy + CDC (E) & 1 & $\mathbf{0.230\pm0.022}$ & $0.311\pm0.076$ & $0.397\pm0.149$ & $\mathbf{0.346\pm0.051}$ \\
FM & 1 & $1.493\pm0.020$ & $3.461\pm0.022$ & $11.651\pm0.007$ & $19.832\pm0.005$ \\
FM & 20 & $0.602\pm0.004$ & $2.048\pm0.027$ & $11.359\pm0.005$ & $19.622\pm0.003$ \\
FM & 50 & $0.633\pm0.005$ & $2.086\pm0.026$ & $11.364\pm0.005$ & $19.625\pm0.003$ \\
CDC-FM & 1 & $1.493\pm0.019$ & $3.461\pm0.022$ & $11.651\pm0.007$ & n.c. \\
CDC-FM & 20 & $0.602\pm0.004$ & $2.048\pm0.027$ & $11.359\pm0.005$ & n.c. \\
CDC-FM & 50 & $0.633\pm0.005$ & $2.086\pm0.026$ & $11.364\pm0.005$ & n.c. \\
MeanFlow & 1 & $1.114\pm0.042$ & $2.888\pm0.058$ & $11.485\pm0.005$ & $19.886\pm0.003$ \\
iMeanFlow & 1 & $1.165\pm0.030$ & $2.911\pm0.061$ & $11.461\pm0.005$ & $19.799\pm0.001$ \\
Shortcut & 1 & $1.155 \pm 0.021$ & $3.185 \pm 0.058$ & $11.508 \pm 0.012$ & $19.755 \pm 0.003$ \\
iCT & 1 & $0.464\pm0.009$ & $0.465\pm0.005$ & $0.477\pm0.002$ & $0.515\pm0.020$ \\
\bottomrule
\end{tabular*}
\caption{Conditional Wasserstein-1 against oracle samples on the conditional-circle task under increasing ambient dimension; lower is better. Mean $\pm$ sample standard deviation across three replicates; n.c.: not completed within the 48-hour allocation. Bold marks the lowest mean per column. All flow budgets reuse the same trained checkpoints.}
\label{tab:synthetic_dim_w1}
\end{table}

\begin{table}[t]
\centering
\footnotesize
\setlength{\tabcolsep}{3pt}
\begin{tabular*}{\linewidth}{@{\extracolsep{\fill}}lcrrrr@{}}
\toprule
Method & NFE & $D=64$ & $D=128$ & $D=256$ & $D=512$ \\
\midrule
Reference Drifting (A) & 1 & $0.452\pm0.010$ & $0.453\pm0.005$ & $0.454\pm0.008$ & $0.456\pm0.006$ \\
KGD (B) & 1 & $0.469\pm0.008$ & $0.469\pm0.009$ & $0.469\pm0.008$ & $0.468\pm0.008$ \\
KGD-CDC (C) & 1 & $0.468\pm0.009$ & $0.469\pm0.008$ & $0.468\pm0.007$ & $0.469\pm0.006$ \\
KGD-proxy (D) & 1 & $0.414\pm0.041$ & $0.409\pm0.016$ & $\mathbf{0.420\pm0.024}$ & $0.419\pm0.003$ \\
KGD + proxy + CDC (E) & 1 & $\mathbf{0.396\pm0.006}$ & $\mathbf{0.408\pm0.011}$ & $0.426\pm0.020$ & $\mathbf{0.414\pm0.001}$ \\
FM & 1 & $0.583\pm0.009$ & $1.100\pm0.003$ & $3.457\pm0.002$ & $5.838\pm0.002$ \\
FM & 20 & $0.455\pm0.006$ & $0.723\pm0.006$ & $3.370\pm0.002$ & $5.774\pm0.001$ \\
FM & 50 & $0.456\pm0.006$ & $0.733\pm0.006$ & $3.371\pm0.002$ & $5.775\pm0.001$ \\
CDC-FM & 1 & $0.583\pm0.009$ & $1.100\pm0.003$ & $3.457\pm0.002$ & n.c. \\
CDC-FM & 20 & $0.455\pm0.006$ & $0.723\pm0.006$ & $3.370\pm0.002$ & n.c. \\
CDC-FM & 50 & $0.456\pm0.006$ & $0.733\pm0.006$ & $3.371\pm0.002$ & n.c. \\
MeanFlow & 1 & $0.536\pm0.021$ & $0.959\pm0.022$ & $3.410\pm0.002$ & $5.852\pm0.001$ \\
iMeanFlow & 1 & $0.532\pm0.016$ & $0.970\pm0.029$ & $3.403\pm0.002$ & $5.826\pm0.001$ \\
Shortcut & 1 & $0.543 \pm 0.007$ & $1.034 \pm 0.014$ & $3.414 \pm 0.003$ & $5.823 \pm 0.003$ \\
iCT & 1 & $0.441\pm0.004$ & $0.446\pm0.009$ & $0.444\pm0.009$ & $0.455\pm0.004$ \\
\bottomrule
\end{tabular*}
\caption{Single-observation Energy Score on the conditional-circle task under increasing ambient dimension; lower is better. Mean $\pm$ sample standard deviation across three replicates; n.c.: not completed within the 48-hour allocation. Bold marks the lowest mean per column. All flow budgets reuse the same trained checkpoints.}
\label{tab:synthetic_dim_es_single}
\end{table}

\begin{table}[t]
\centering
\footnotesize
\setlength{\tabcolsep}{3pt}
\begin{tabular*}{\linewidth}{@{\extracolsep{\fill}}lcrrrr@{}}
\toprule
Method & NFE & $D=64$ & $D=128$ & $D=256$ & $D=512$ \\
\midrule
Reference Drifting (A) & 1 & $0.451\pm0.001$ & $0.452\pm0.002$ & $0.454\pm0.001$ & $0.455\pm0.002$ \\
KGD (B) & 1 & $0.468\pm0.001$ & $0.468\pm0.002$ & $0.469\pm0.002$ & $0.468\pm0.002$ \\
KGD-CDC (C) & 1 & $0.468\pm0.002$ & $0.468\pm0.003$ & $0.469\pm0.002$ & $0.469\pm0.001$ \\
KGD-proxy (D) & 1 & $0.411\pm0.036$ & $\mathbf{0.406\pm0.013}$ & $\mathbf{0.418\pm0.028}$ & $0.416\pm0.004$ \\
KGD + proxy + CDC (E) & 1 & $\mathbf{0.395\pm0.005}$ & $0.408\pm0.011$ & $0.423\pm0.024$ & $\mathbf{0.415\pm0.006}$ \\
FM & 1 & $0.584\pm0.004$ & $1.099\pm0.005$ & $3.457\pm0.003$ & $5.838\pm0.001$ \\
FM & 20 & $0.455\pm0.001$ & $0.723\pm0.008$ & $3.370\pm0.002$ & $5.774\pm0.001$ \\
FM & 50 & $0.456\pm0.001$ & $0.732\pm0.008$ & $3.371\pm0.002$ & $5.775\pm0.001$ \\
CDC-FM & 1 & $0.584\pm0.004$ & $1.099\pm0.005$ & $3.457\pm0.003$ & n.c. \\
CDC-FM & 20 & $0.455\pm0.001$ & $0.723\pm0.008$ & $3.370\pm0.002$ & n.c. \\
CDC-FM & 50 & $0.456\pm0.001$ & $0.732\pm0.008$ & $3.371\pm0.002$ & n.c. \\
MeanFlow & 1 & $0.538\pm0.012$ & $0.959\pm0.020$ & $3.410\pm0.001$ & $5.852\pm0.001$ \\
iMeanFlow & 1 & $0.534\pm0.009$ & $0.970\pm0.027$ & $3.403\pm0.001$ & $5.826\pm0.001$ \\
Shortcut & 1 & $0.542 \pm 0.005$ & $1.033 \pm 0.013$ & $3.413 \pm 0.003$ & $5.823 \pm 0.003$ \\
iCT & 1 & $0.441\pm0.000$ & $0.442\pm0.003$ & $0.444\pm0.002$ & $0.452\pm0.001$ \\
\bottomrule
\end{tabular*}
\caption{Oracle-averaged Energy Score on the conditional-circle task under increasing ambient dimension; lower is better. Mean $\pm$ sample standard deviation across three replicates; n.c.: not completed within the 48-hour allocation. Bold marks the lowest mean per column. All flow budgets reuse the same trained checkpoints.}
\label{tab:synthetic_dim_es_oracle}
\end{table}

\subsection{Synthetic cat-to-dog stroke experiment}
\label{app:sketch}

\begin{figure}[h]
  \centering
  \includegraphics[width=\textwidth]{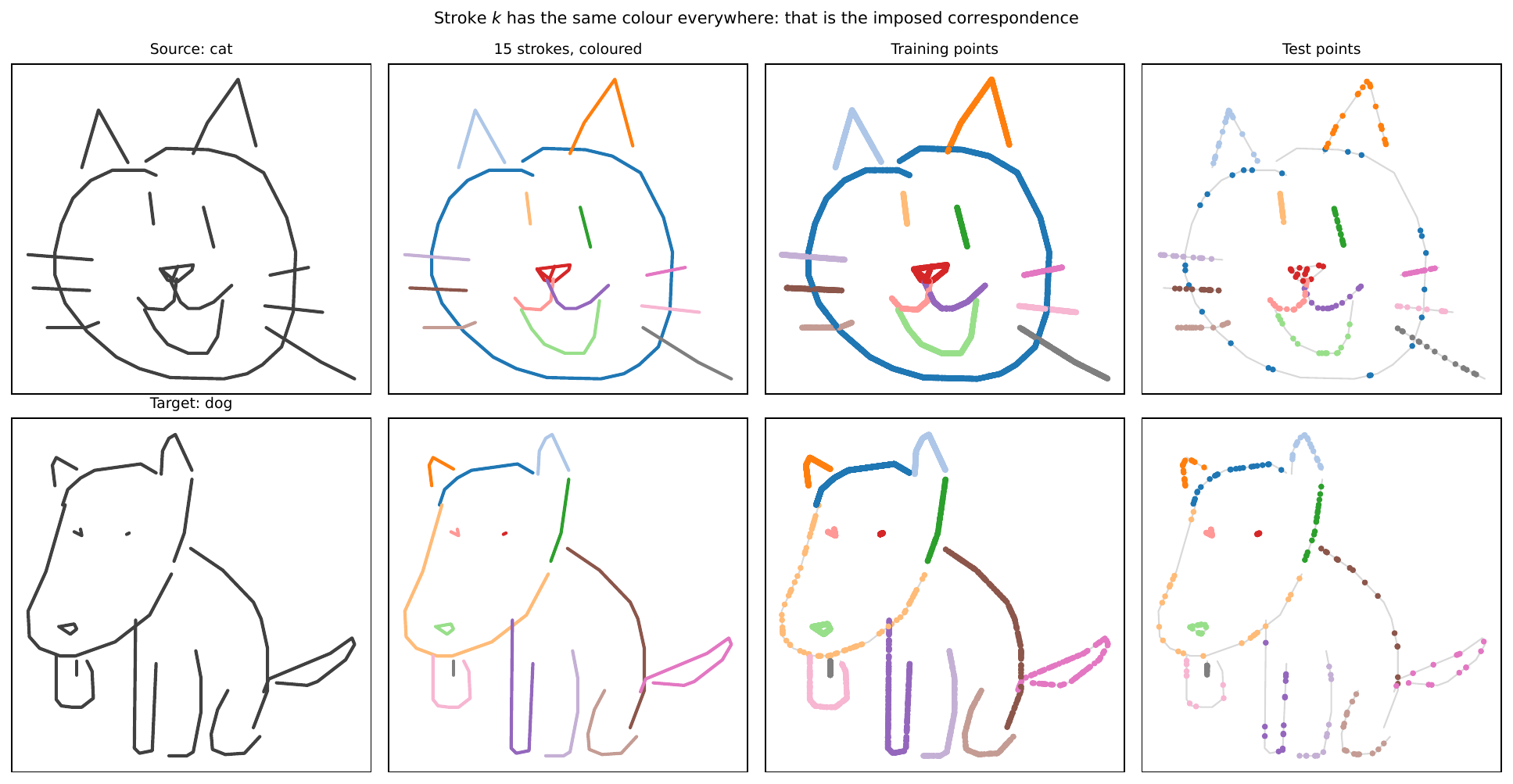}
  \caption{Construction of the cat$\to$dog task: source (top) and target (bottom). Each
  drawing has 15 strokes, and stroke $k$ has the same colour in both. A training pair takes
  a point uniformly along the cat's ink, so each stroke in proportion to its length, and
  pairs it with an independent point drawn uniformly along the dog stroke with the same
  index. The conditional of any cat point is therefore the whole matching dog stroke. Test
  sources choose their stroke uniformly (5000 training pairs, 256 test sources). These
  colours are used for generated points throughout.}
  \label{fig:sketch_strokes}
\end{figure}

\paragraph{Construction.}
We use one fixed cat drawing and one fixed dog drawing from Quick, Draw!\ \cite{googlequickdraw}, each containing 15 strokes.
The dataset represents strokes as sequences of two-dimensional pen positions.
We treat each stroke as a polyline through its recorded pen positions and draw points uniformly along its ink length, rather than choosing among the recorded positions.
Stroke \(j\) in the source drawing is assigned to stroke \(j\) in the target drawing.
The cross-drawing correspondence is imposed by our synthetic construction.
The same drawing pair is used across replicates.

Let \(\gamma_j^{\mathrm{s}},\gamma_j^{\mathrm{t}}:[0,1]\to\mathbb{R}^2\) parameterize the source and target strokes by normalized arc length, and let \(\ell_j^{\mathrm{s}}\) be the length of source stroke \(j\).
Training pairs follow
\[
\Pr(J=j)=\frac{\ell_j^{\mathrm{s}}}{\sum_{k=1}^{15}\ell_k^{\mathrm{s}}},  %This is the probability of picking a stroke. it is adjusted based on length, so that longer strokes are picked more often than shorter ones.
\qquad
U,V\overset{\mathrm{iid}}{\sim}\operatorname{Uniform}(0,1),
\qquad
X=\gamma_J^{\mathrm{s}}(U),\quad Y=\gamma_J^{\mathrm{t}}(V),
\]
with \(U\) and \(V\) independent of \(J\).
Thus, except at points where source strokes cross, every position on a given source stroke shares the same target distribution: a point spread uniformly along the ink of the corresponding target stroke.
Unlike the moving conditional arcs in the circle experiment, this construction has 15 stroke-specific conditional laws.
Training reveals one sampled target per source.
Independent draws of \(V\) provide oracle targets at each held-out condition.

Nearby points on different source strokes can have different target conditionals.
Consequently, this geometry tests source-neighborhood transfer where spatial proximity need not imply conditional similarity.
The results alone do not isolate errors caused by neighborhood mixing from errors introduced while fitting the generator.

\paragraph{Replicates and ambient dimensions.}
We generate 5,000 training pairs per replicate and use three paired dataset/training seeds, 42, 43, and 44.
Test evaluation uses 256 source conditions with uniform stroke sampling, giving each conditional equal probability rather than weighting it by source-stroke length.
We evaluate ambient dimensions \(D\in\{2,8,64,256\}\).
For \(D>2\), independent fixed random matrices with orthonormal columns embed the source and target coordinates, as in Appendix~\ref{app:synthetic}.
These embeddings preserve distances between data points and the underlying conditional law, while increasing the ambient dimensions presented to the models.

\paragraph{Training and evaluation.}
We compare Reference Drifting, KGD, KGD with the proxy and CDC (E), FM, CDC-FM, MeanFlow, iMeanFlow, Shortcut, and iCT.
The sketch campaign uses a 200,000-update ceiling, patience of ten validation checks, and a 24-hour wall-clock limit per run; a run that reaches the wall is scored at the checkpoint selected up to that point.
The generators contain approximately 3.17 million parameters at \(D=2\) and 3.56 million at \(D=256\), with small differences for method-specific conditioning.
Its training settings are the Sketch column of Table~\ref{tab:training_configuration}, a separate configuration from the smaller circle models.
We report conditional \(W_1\) against oracle samples and oracle-averaged ES, averaged over test conditions and then summarized across three replicates.
FM and CDC-FM are evaluated at 1, 20, and 50 NFE using the same selected checkpoint; all other methods use one NFE.

\paragraph{Conditional recovery.}
Tables~\ref{tab:sketch_w1} and~\ref{tab:sketch_es_oracle} summarize the dimension-wise results.
CMD variant E has the lowest mean conditional \(W_1\) at all four dimensions: \(0.091\), \(0.095\), \(0.088\), and \(0.084\) at \(D=2,8,64,256\).
Its nearest competitor is FM at 20 NFE in low dimension (\(0.108\) at \(D=2\), \(0.113\) at \(D=8\)) and KGD in high dimension (\(0.183\) at \(D=64\), \(0.179\) at \(D=256\)), while Reference Drifting obtains \(0.250\)--\(0.337\).
CMD therefore retains its Wasserstein advantage through the full sweep, and its absolute error does not grow with dimension, whereas every non-drifting method degrades (FM at 20 NFE rises from \(0.108\) to \(0.763\)).

The ES comparison supports the same conclusion with one exception at \(D=8\), where FM at 50 NFE achieves oracle ES \(0.115\) against \(0.120\) for CMD despite a larger \(W_1\) (\(0.114\) versus \(0.095\)).
At \(D=64\) and \(D=256\), CMD has the lowest oracle ES (\(0.110\), \(0.112\)) with KGD close behind (\(0.115\), \(0.113\)).
Agreement between the two distributional criteria is thus substantive rather than an identity of all finite-sample rankings.

\paragraph{Numerical outcomes.}
CDC-FM follows the published update, which eigendecomposes a \(D\times D\) local covariance for every training example.
Seven of its twelve runs reached the 24-hour wall and are scored at their selected checkpoint (14.5k--77k updates); the other five stopped on patience.
Its scores are therefore a fixed-budget outcome rather than a converged one.
Two Reference Drifting runs (\(D=2\), \(D=256\)) also reached the wall.
One Shortcut run at \(D=8\) reached the update ceiling.
Every remaining run stopped by patience.

\begin{table}[t]
\centering
\footnotesize
\setlength{\tabcolsep}{3pt}
\begin{tabular*}{\linewidth}{@{\extracolsep{\fill}}lcrrrr@{}}
\toprule
Method & NFE & $D=2$ & $D=8$ & $D=64$ & $D=256$ \\
\midrule
Reference Drifting (A) & 1 & $0.250\pm0.026^{w}$ & $0.246\pm0.062$ & $0.283\pm0.033$ & $0.337\pm0.082^{w}$ \\
KGD (B) & 1 & $0.118\pm0.007$ & $0.164\pm0.004$ & $0.183\pm0.001$ & $0.179\pm0.004$ \\
KGD + proxy + CDC (E) & 1 & $0.091\pm0.012$ & $0.095\pm0.012$ & $0.088\pm0.014$ & $0.084\pm0.007$ \\
FM & 1 & $0.178\pm0.012$ & $0.198\pm0.014$ & $0.452\pm0.023$ & $1.985\pm0.046$ \\
FM & 20 & $0.108\pm0.016$ & $0.113\pm0.017$ & $0.333\pm0.033$ & $0.763\pm0.024$ \\
FM & 50 & $0.110\pm0.017$ & $0.114\pm0.017$ & $0.339\pm0.033$ & $0.788\pm0.019$ \\
CDC-FM & 1 & $0.206\pm0.038^{w}$ & $0.274\pm0.047^{w}$ & $0.786\pm0.076^{w}$ & $1.947\pm0.010^{w}$ \\
CDC-FM & 20 & $0.145\pm0.042^{w}$ & $0.198\pm0.067^{w}$ & $0.688\pm0.076^{w}$ & $0.781\pm0.028^{w}$ \\
CDC-FM & 50 & $0.148\pm0.043^{w}$ & $0.202\pm0.069^{w}$ & $0.696\pm0.077^{w}$ & $0.819\pm0.036^{w}$ \\
MeanFlow & 1 & $0.232\pm0.037$ & $0.318\pm0.043$ & $0.475\pm0.105$ & $1.043\pm0.011$ \\
iMeanFlow & 1 & $0.271\pm0.077$ & $0.476\pm0.244$ & $0.392\pm0.023$ & $0.976\pm0.008$ \\
Shortcut & 1 & $0.173 \pm 0.042$ & $0.178 \pm 0.021$ & $0.636 \pm 0.211$ & $0.867 \pm 0.008$ \\
iCT & 1 & $0.172\pm0.034$ & $0.219\pm0.007$ & $0.484\pm0.272$ & $0.639\pm0.249$ \\
\bottomrule
\end{tabular*}
\caption{Conditional Wasserstein-1 on the cat-to-dog stroke task; lower is better.
Mean $\pm$ sample standard deviation across three replicates.
$^{w}$: includes replicates stopped by the 24-hour wall and scored at their selected checkpoint (all three for CDC-FM at $D=8$ and $D=64$, two at $D=256$, one otherwise).
The FM and CDC-FM inference budgets reuse each trained checkpoint.}
\label{tab:sketch_w1}
\end{table}

\begin{table}[t]
\centering
\footnotesize
\setlength{\tabcolsep}{3pt}
\begin{tabular*}{\linewidth}{@{\extracolsep{\fill}}lcrrrr@{}}
\toprule
Method & NFE & $D=2$ & $D=8$ & $D=64$ & $D=256$ \\
\midrule
Reference Drifting (A) & 1 & $0.169\pm0.012^{w}$ & $0.168\pm0.022$ & $0.184\pm0.015$ & $0.208\pm0.035^{w}$ \\
KGD (B) & 1 & $0.126\pm0.004$ & $0.121\pm0.001$ & $0.115\pm0.002$ & $0.113\pm0.003$ \\
KGD + proxy + CDC (E) & 1 & $0.115\pm0.007$ & $0.120\pm0.008$ & $0.110\pm0.009$ & $0.112\pm0.007$ \\
FM & 1 & $0.171\pm0.010$ & $0.166\pm0.010$ & $0.292\pm0.022$ & $0.679\pm0.009$ \\
FM & 20 & $0.117\pm0.006$ & $0.116\pm0.005$ & $0.202\pm0.019$ & $0.466\pm0.023$ \\
FM & 50 & $0.117\pm0.006$ & $0.115\pm0.005$ & $0.203\pm0.019$ & $0.464\pm0.023$ \\
CDC-FM & 1 & $0.197\pm0.034^{w}$ & $0.227\pm0.038^{w}$ & $0.477\pm0.034^{w}$ & $0.673\pm0.009^{w}$ \\
CDC-FM & 20 & $0.131\pm0.019^{w}$ & $0.147\pm0.023^{w}$ & $0.432\pm0.057^{w}$ & $0.464\pm0.023^{w}$ \\
CDC-FM & 50 & $0.131\pm0.019^{w}$ & $0.147\pm0.024^{w}$ & $0.430\pm0.056^{w}$ & $0.464\pm0.022^{w}$ \\
MeanFlow & 1 & $0.187\pm0.016$ & $0.241\pm0.033$ & $0.344\pm0.089$ & $0.504\pm0.018$ \\
iMeanFlow & 1 & $0.214\pm0.042$ & $0.358\pm0.169$ & $0.277\pm0.016$ & $0.504\pm0.020$ \\
Shortcut & 1 & $0.142 \pm 0.016$ & $0.138 \pm 0.006$ & $0.404 \pm 0.144$ & $0.472 \pm 0.018$ \\
iCT & 1 & $0.141\pm0.018$ & $0.156\pm0.002$ & $0.304\pm0.174$ & $0.428\pm0.195$ \\
\bottomrule
\end{tabular*}
\caption{Oracle-averaged Energy Score on the cat-to-dog stroke task; lower is better.
Mean $\pm$ sample standard deviation across three replicates.
$^{w}$: includes replicates stopped by the 24-hour wall and scored at their selected checkpoint (all three for CDC-FM at $D=8$ and $D=64$, two at $D=256$, one otherwise).
The FM and CDC-FM inference budgets reuse each trained checkpoint.}
\label{tab:sketch_es_oracle}
\end{table}

\end{document}